\documentclass[pdflatex,iicol,sn-nature]{sn-jnl}

\usepackage{graphicx}
\usepackage{amsmath,amssymb,amsfonts}
\usepackage{multirow,booktabs}
\usepackage{xfrac,nicefrac,xspace}
\usepackage{siunitx}
\DeclareSIUnit{\kcal}{kcal}
\usepackage{xcolor}
\usepackage{xurl}
\newcommand{\trans}{\textit{trans}}
\newcommand{\cis}{\textit{cis}}
\newcommand{\aiqmdft}{AIQM3-DFT\xspace}
\newcommand{\aiqmccsd}{AIQM3-CCSD\xspace}

\usepackage{cleveref}
\usepackage{placeins}
\providecommand{\Azobenzene}{Azobenzene\xspace}

\usepackage{tabularx}
\newcommand{\FoMEsetitem}[2]{\expandafter\def\csname FoMEitem@#1\endcsname{#2}}
\DeclareRobustCommand{\FoMEitemref}[1]{%
  \ifcsname FoMEitem@#1\endcsname
    \csname FoMEitem@#1\endcsname
  \else
    \PackageError{FoME}{No display-item mapping for #1}{Check FoME-ED-refs.tex}%
  \fi}
\let\suppref\FoMEitemref

\FoMEsetitem{secA1}{Supplementary Note~1}
\FoMEsetitem{eq:eta-limit}{Supplementary Equation~(1)}
\FoMEsetitem{tab:prompt-structure}{Supplementary Table~1}
\FoMEsetitem{alg:iterative-finetune}{Supplementary Algorithm~1}
\FoMEsetitem{tab:prompt-templates}{Supplementary Tables~1--4}

\FoMEsetitem{tab:benchmark-table}{Extended Data Table~\ref{tab:benchmark-table}}
\FoMEsetitem{fig:finetuning-distribution-shift}{Extended Data Fig.~\ref{fig:finetuning-distribution-shift}}
\FoMEsetitem{fig:property-grids}{Extended Data Fig.~\ref{fig:property-grids}}
\FoMEsetitem{fig:class_calibration}{Extended Data Fig.~\ref{fig:class_calibration}}
\FoMEsetitem{fig:uniqueness_share}{Extended Data Fig.~\ref{fig:uniqueness_share}}
\FoMEsetitem{fig:ab-acc}{Extended Data Fig.~\ref{fig:ab-acc}}
\FoMEsetitem{tab:comp-table}{Extended Data Table~\ref{tab:comp-table}}

\begin{document}

\title[Fusion of Molecular Experts]{Fusion of Molecular Experts: Large Language Models for Multi-Objective Photoswitch Design}

\author[1]{\fnm{Marcel} \sur{König}}\email{koenig@ismd.tu-darmstadt.de}

\author[2]{\fnm{Franziska S.-C.} \sur{Lissel}}\email{franziska.lissel@tuhh.de}

\author[3]{\fnm{Kristian} \sur{Kersting}}\email{kristian.kersting@tu-darmstadt.de}

\author[1]{\fnm{Michael A.} \sur{Kraus}}\email{kraus@ismd.tu-darmstadt.de}

\author[4]{\fnm{Dominik L.} \sur{Michels}}\email{michels@cs.tu-darmstadt.de}

\affil[1]{\orgdiv{Institute of Structural Mechanics and Design}, \orgname{Technical University of Darmstadt}, \orgaddress{\country{Germany}}}

\affil[2]{\orgdiv{Institute of Applied Polymer Physics}, \orgname{Hamburg University of Technology}, \orgaddress{\country{Germany}}}

\affil[3]{\orgdiv{Institute of Artificial Intelligence and Machine Learning}, \orgname{Technical University of Darmstadt}, \orgaddress{\country{Germany}}}

\affil[4]{\orgdiv{Institute of Intelligent Algorithms in Modeling and Simulation}, \orgname{Technical University of Darmstadt}, \orgaddress{\country{Germany}}}

\abstract{Large language models (LLMs) can propose molecules, but it is unclear whether they can optimize several quantum-chemical properties at once when data are scarce and evaluations costly. We examine this for molecular solar thermal energy storage, where photoswitches must balance competing properties. In our Fusion of Molecular Experts (FoME) framework, one LLM per property generates azobenzene-based photoswitches; experts are coupled through a preference-weighted fitness and iteratively fine-tuned on quantum-chemical feedback. This feedback comes from a pipeline built on the AIQM3 neural-network potential, which we benchmark against density functional theory and experimental data. Across six experiments, prompting alone yields valid, novel structures but no property shift. Iterative fine-tuning shifts property distributions with proprietary and open-weight models, raising the median activation barrier, which governs the storage lifetime, by 2.95 and 5.65~kcal/mol, respectively. With two experts, FoME raises the joint fitness of activation barrier and energy density under all tested preference vectors and produces diverse pools of novel candidates that can be coarsely steered towards a chosen region of the Pareto front. The loop also enriches subclasses whose barriers the pipeline overestimates, and gradually loses uniqueness. These results show how LLM-driven multi-objective design can be made to work with scarce data and expensive oracles, and identify the calibration coverage of the quantum-chemical oracle as its main limitation.}

\keywords{Molecular solar thermal energy storage, \Azobenzene photoswitches, Large language models, Multi-objective molecular optimization, Inverse molecular design, Machine-learning interatomic potentials}

\maketitle

\phantomsection\label{sec1}

Molecular photoswitches, with their ability to isomerize into metastable isomers under solar irradiation and release the stored energy as heat on demand, are promising materials for emission-free storage of solar energy over long periods without conversion to electricity.
Most state-of-the-art molecular solar thermal energy storage (MOST) photoswitches are hand-designed derivatives of a small number of well-studied scaffolds, notably azobenzene, norbornadiene/quadricyclane (NBD/QC) and dihydroazulene/vinylheptafulvene (DHA/VHF). These have been optimized over decades largely through trial-and-error synthesis and characterization. Designing such molecules requires balancing several properties at once, such as energy density, half-life, and spectral overlap, which can only be estimated reliably by costly quantum-chemical calculations, while experimental data remains scarce.

Machine learning offers a promising approach for the data-driven discovery of new photoswitchable candidates. Past research has focused on various methods, such as crafting specialized performance descriptors to drive prediction models~\citep{griffithsDatadrivenDiscoveryMolecular2022, juMachineLearningEnables2021, wuMachineLearningAccelerating2020} and using them as surrogates to screen enumerated libraries~\citep{hillers-bendtsenSearchingChemicalSpace2023, axelrodThermalHalfLivesAzobenzene2023} or to guide search over fixed scaffolds~\citep{reeVirtualScreeningNorbornadienebased2021}. However, data availability and the nature of non-differentiable molecule spaces hinder their effectiveness. Specifically, inconsistent reporting formats in chemical literature complicate the extraction of compound data and their corresponding properties. Machine learning methods are currently limited to low-data regimes, as there is no general benchmark or dataset covering a multitude of relevant quantum-chemical properties.

Large language models (LLMs) have been shown to perform well on the conditional generation of novel molecular candidates in the low-data setting. They do not suffer from limitations of custom-tailored molecular fingerprints and restrictions in the output size compared to other chemical language models. Rather, their fundamental strength lies in the versatile processing of tokenized text input and their zero-shot and in-context learning (ICL) capabilities. 
Foundation models pretrained on large corpora that include chemical literature, databases and molecular string representations acquire substantial prior knowledge of chemical structures and their properties~\citep{mirza_framework_2025, jablonkaLeveragingLargeLanguage2024}. Because SMILES strings follow a formal grammar, these models can process and generate molecules much as they do natural language~\citep{weininger_smiles_1988, bagalMolGPTMolecularGeneration2022, bjerrumSMILESEnumerationData2017}. Fine-tuning on task-specific data then directs this general knowledge towards the region of chemical space of interest, enabling inverse design and property prediction even in the low-data regime~\citep{skinniderChemicalLanguageModels2021, moret_generative_2020}.
For instance, Jablonka et~al.~\citep{jablonkaLeveragingLargeLanguage2024} use an iterative fine-tuning approach to shift the HOMO--LUMO gap distribution of molecule pools generated by the LLM over instructed target values, demonstrating their potential in inverse molecule design tasks.

A growing body of work applies large language models to molecular design, and the approaches most relevant to ours can be grouped along a few lines. A first line couples LLMs with in-context learning and retrieval augmentation: Li et~al.~\citep{liLargeLanguageModels2024} treat molecules as an in-context learning problem for captioning and property tasks, while Qian et~al.~\citep{qianPredictiveChemistryAugmented2023} augment predictive chemistry with text retrieval for retrosynthesis. Wang et~al.~\citep{wangRetrievalbasedControllableMolecule2023} combine a retrieval database with an encoder--decoder architecture for controllable generation, and Chen et~al.~\citep{chenChemistXLargeLanguage2024} build an agent for reaction-condition recommendation. A second line uses zero-shot generation refined by domain feedback in an iterative paradigm~\citep{leUtilizingLargeLanguage2024}. A third line embeds LLMs within evolutionary search over chemical space~\citep{wangEfficientEvolutionarySearch2024a, liuLargeLanguageModel2024, guevorguianSmallMoleculeOptimization2024}, and hybrid schemes such as MOLLM~\citep{ranMOLLMMultiObjectiveLarge2025} combine LLM-based proposal with multi-objective optimization; we share the multi-objective generate--evaluate--select loop, but update separate property experts by iterative fine-tuning against an expensive quantum-chemical oracle. Objective decomposition for many-objective molecular optimization has also been explored without LLMs by Shin et~al.~\citep{shinDynamicManyObjectiveMolecular2024}. Agentic systems range from multi-purpose assistants for molecule optimization~\citep{yeDrugAssistLargeLanguage2023} to tool-augmented models~\citep{m.branAugmentingLargeLanguage2024}, forward and inverse materials design coupled to machine-learned force fields~\citep{choudharyAtomGPTAtomisticGenerative2024a}, and autonomous materials-discovery agents~\citep{jiaLLMatDesignAutonomousMaterials2024}.

Complementary work studies the generative behavior of chemical language models more directly, including SMILES enumeration as data augmentation~\citep{bjerrumSMILESEnumerationData2017} and the role of (in)valid SMILES strings in navigating sparsely populated chemical space~\citep{skinniderChemicalLanguageModels2021, skinniderInvalidSMILESAre2024}. Pretrained transformer models such as MolGPT~\citep{bagalMolGPTMolecularGeneration2022} and transfer-learning architectures for porous and metal--organic materials~\citep{kangMultimodalPretrainingTransformer2023, parkPMTransformerUniversalTransfer2023} provide further generative backbones. Finally, virtual screening has been applied to photoswitch and energy-storage chemistry, including thermal half-lives of azobenzenes~\citep{axelrodThermalHalfLivesAzobenzene2023}, norbornadiene-based MOST systems~\citep{reeVirtualScreeningNorbornadienebased2021} and their heteroatom-bridged derivatives~\citep{oberhof_searching_2025}, bicyclic dienes as storage candidates~\citep{hillers-bendtsenSearchingChemicalSpace2023}, DHA/VHF couples at the scale of $2.3\times10^{11}$
candidates~\citep{koerstz_high_2021}, excited-state neural-network potentials~\citep{martykaOMNIP2xUniversalNeural2025}, large-scale enumeration of chemical space~\citep{finkVirtualExplorationChemical2007}, and machine-learning models for photophysical and photovoltaic properties~\citep{juMachineLearningEnables2021, wuMachineLearningAccelerating2020}.

Closest to our work, generative models have recently been applied to photoswitch design directly. Strothmann et~al.~\citep{strothmann_machine_2025} fine-tuned a chemical recurrent neural network on a curated photoswitch dataset to decorate spiropyran scaffolds and validated selected candidates by synthesis and experimental characterization, while Hu et~al.~\citep{hu_discovering_2024} generated photoswitchable molecules for light-responsive drug delivery with transformer language models fine-tuned on QM7b excitation energies, aligned via direct preference optimization and evaluated by TD-DFT. Both target applications other than solar energy storage. In contrast, we address azobenzene-based MOST systems, evaluate every candidate with a quantum-chemical pipeline for thermal barriers and storage enthalpies, and steer several objectives simultaneously by scalarized selection within an iterative fine-tuning loop.
To the best of our knowledge, no prior work has addressed the LLM-driven multi-objective optimization directly at the level of quantum-chemical MOST properties, which is the gap this work targets.

Here, we investigate whether language models, iteratively fine-tuned on quantum-chemical feedback, can steer the generation of azobenzene photoswitches towards several MOST-relevant properties simultaneously, and where this approach fails. We treat MOST as a demanding test case for a broader class of design problems: several competing objectives, a small set of labeled molecules, and an oracle that is both expensive and imperfect. Beyond proposing new candidate photoswitches, we therefore aim to determine which ingredients of an LLM-driven optimization loop are necessary, how precisely the loop can be steered, and which failure modes must be controlled before its proposals can be trusted.

The main contributions of this work are the following. We propose a Fusion of Molecular Experts framework that combines multi-objective optimization with iterative fine-tuning, using one expert language model per target property for generation and a specialized QM pipeline as oracle function. 
We introduce an automated and standardized estimation of MOST-relevant properties based on universal machine-learning interatomic potentials, which yields consistent fitness scores across candidates without requiring matched experimental reference conditions. To the best of our knowledge, this is the first application of an LLM-based optimization framework to MOST photoswitch systems.

\section{Results}\label{sec3}

We conduct a sequence of six experiments of increasing complexity to incrementally build and evaluate the fine-tuned molecular expert optimization.

\subsection{Fusion of Molecular Experts}

The Fusion of Molecular Experts (FoME) procedure decomposes the multi-objective design problem into $N_p$ single-property subproblems, each handled by a dedicated language model. For every property $P_i$ we instantiate an \emph{expert} LLM whose role is to propose molecules that improve its assigned property. Specialization is achieved either through prompting, in the case of foundation-model experts, or through single-property iterative fine-tuning on the jointly selected pool, with each expert conditioned on its own property value, in the case of fine-tuned experts. In both cases each expert only has to model a one-dimensional, well-conditioned distribution rather than the full multi-objective landscape, which is the main motivation for the decomposition.

One optimization step proceeds as follows. Starting from a current pool of photoswitches, each of the $N_p$ experts proposes a fixed number of new candidates that improve its property. The union of all newly generated molecules forms the candidate set. Every candidate is then \emph{evaluated}: for iterative fine-tuning the candidates' property values are calculated with our specialized quantum-chemical pipeline described in detail in \suppref{secA1}. For foundation model cross-evaluation each expert assigns its property score to all candidates, including those proposed by the other experts. The property values are combined into the weighted fitness using the preference vector $\alpha$, and ranked accordingly. The Top--$K$ molecules that pass the current score-threshold are retained as the new pool and, in the fine-tuned variant, the experts are subsequently refined on the updated pool before the next step. Iterating this generate--evaluate--select loop drives the pool towards the Pareto front, while the choice of $\alpha$ determines which region of that front is favored.

The experiments of \Cref{sec2} are reported below in the following order: foundation-model baselines first and fine-tuned experts second, and the top-ranked candidates last. In each case, generated photoswitches are checked for chemical validity and novelty---cross-referenced against PubChem and our curated dataset drawn from over $300$ publications---and their structural diversity is measured. MOST-relevant properties are estimated with the pipeline of \suppref{secA1}.

\subsection{Foundation model baselines}

The baseline for azo-based photoswitch design is established by evaluating the capabilities of foundation models to understand the specific chemical space, investigating the generation of valid, novel, and diverse photoswitches for the one-dimensional optimization.

\subsubsection*{One-dimensional zero-shot and few-shot}
Starting with 1D optimization, we test the ability of the foundation model GPT-4.1-mini to conditionally generate new azo-based photoswitches to gradually increase the activation barrier and energy density of the \trans--\cis\ isomers. Given a fixed target value, we prompt the model to suggest novel photoswitches that achieve that property value, sampling around four quantiles and one extrapolation case based on our training data distribution. In the few-shot experiment, we additionally aim to see whether feeding the foundation model with examples improves the proposed molecules in the context of property optimization. 
We sample a diverse subset of molecules from our training dataset with properties closest to the requested target values and present them to the foundation model together with their property values for in-context learning (ICL).

\begin{figure*}[tp]
    \centering
    \includegraphics[width=\linewidth,height=0.59\textheight,keepaspectratio]{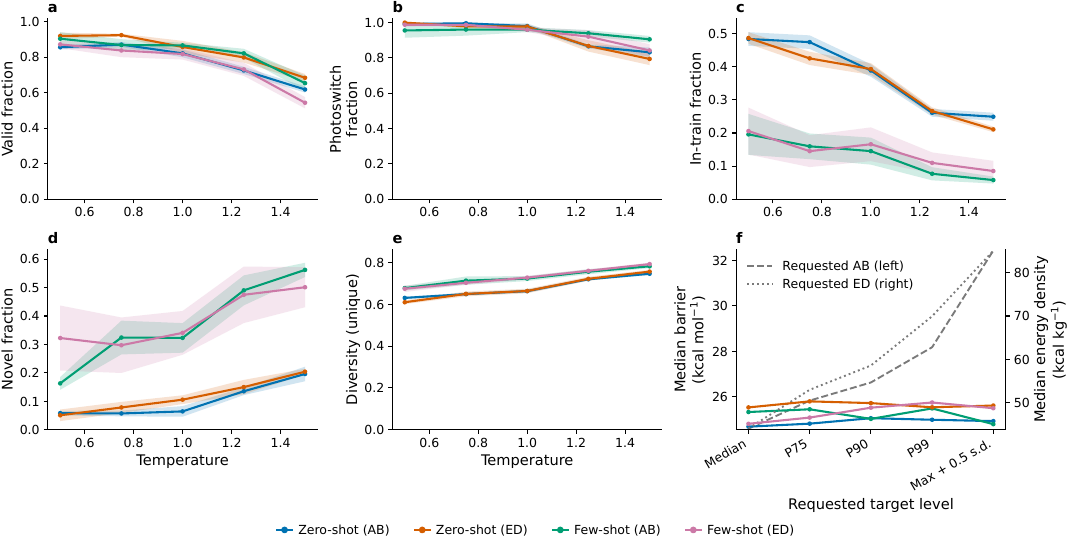}
    \caption{One-dimensional zero- and few-shot experiment results for prompting GPT-4.1-mini for novel azobenzene photoswitches, shown against the sampling temperature. Each step of a run is split by the temperature a molecule was generated at, and the band gives the standard error over the five steps of each run. The valid fraction (a) is the share of generated strings that RDKit can parse, and the photoswitch fraction (b) the share of valid molecules that additionally carry an intact azo motif. The in-train fraction (c) refers to the raw valid generations, so a molecule the model emits several times within a step contributes several times. The novel fraction (d) counts only photoswitches that are absent from both the training set and PubChem and that have not been produced at any earlier point of the run, so each unique molecule is credited to the step in which it first appears. The diversity (e) is the internal diversity of the distinct molecules. Panel (f) shows the median property of the distinct molecules of each step against the requested target level, with the barrier on the left and the energy density on the right axis. The requested P50, P75, P90, P99 and maximum + 0.5 s.d. levels correspond to $\SI{24.6}{\kcal\per\mol}$, $\SI{25.8}{\kcal\per\mol}$, $\SI{26.6}{\kcal\per\mol}$, $\SI{28.2}{\kcal\per\mol}$ and $\SI{32.5}{\kcal\per\mol}$ for the activation barrier and to $\SI{44.1}{\kcal\per\kilogram}$, $\SI{53.0}{\kcal\per\kilogram}$, $\SI{58.6}{\kcal\per\kilogram}$, $\SI{69.9}{\kcal\per\kilogram}$ and $\SI{85.0}{\kcal\per\kilogram}$ for the energy density, while the generated medians remain between $\SI{24.7}{\kcal\per\mol}$ and $\SI{25.5}{\kcal\per\mol}$ and between $\SI{45.2}{\kcal\per\kilogram}$ and $\SI{50.3}{\kcal\per\kilogram}$, respectively.
}
    \label{fig:zero-few-shot-valid-novel}
\end{figure*}

Our results indicate that validity and novelty trade off against each other as a function of sampling temperature (\Cref{fig:zero-few-shot-valid-novel}). Higher temperature values introduce more errors in SMILES construction while increasing the novelty and uniqueness of the proposed molecules.

The fraction of valid SMILES strings generated by GPT-4.1-mini stays at or above $81.7\%$ for temperatures up to $1.0$ and falls off gradually to $54.3\%$ at the highest temperature of $1.5$.
The more important indicator is the fraction of SMILES strings that match the photoswitch definition instructed in the system prompt. Here, these experiments consistently show that between $72\%$ and $80\%$ of valid SMILES across one-dimensional baseline configurations (see \suppref{tab:benchmark-table}) are actual photoswitches validated by our structure parsing rules, indicating strong instruction following capabilities even for higher temperature values.

Additionally, internal pool diversity measured by the mean pairwise Tanimoto distance~\citep{polykovskiy_molecular_2020} also correlates with temperature. Novelty increases almost monotonically from around $5\%$ to $20\%$ for zero-shot and from $16\%$--$32\%$ to $50\%$--$56\%$ for the few-shot experiment while the internal diversity grows gradually from around $0.61$ to at least $0.75$--$0.79$ across experiments.
However, the baseline model fails to capture the underlying property mapping. Across the four sampling quantiles (P50, P75, P90, P99) and the extrapolation (E), the median properties of the generated pools fluctuate slightly around the training data median in both methods, achieving a maximum of $\SI{25.47}{\kcal\per\mol}$ for activation barrier and $\SI{50.32}{\kcal\per\kg}$ for energy density. For context, an initial target for NBD-QC energy densities is above $\SI{71.7}{\kcal\per\kg}$ ($\SI{0.3}{\mega\joule\per\kg}$)~\citep{orrego-hernandez_engineering_2020}, and an activation barrier of $\SI{26.3}{\kcal\per\mol}$ ($\SI{110}{\kilo\joule\per\mol}$) is sufficient for day to night storage~\citep{borjessonEfficiencyLimitMolecular2013}. 

Giving the model definite examples of molecules that are close to the instructed target value (few-shot) does not improve the results over a mere zero-shot approach. Therefore the baseline methods are able to generate novel azobenzene photoswitches with moderate diversity but lack the capability of single-target optimization for MOST-relevant properties.

\subsubsection*{Multi-dimensional few-shot and baseline FoME}

The absence of clear optimization trends in the single-property regime motivated our next set of experiments. Recognizing that MOST materials are fundamentally governed by multi-objective trade-offs, we investigated whether simultaneously targeting multiple objectives reveals optimization trajectories towards high-value regions. Given that static zero- and few-shot distributions remained relatively similar to the training data, we next tested whether the nature of the structure-property mapping limits improvements in individual properties while still allowing co-optimization across the multi-dimensional trade-off surface.

We first evaluated the unconstrained multi-dimensional few-shot regime, omitting explicit target boundaries in the prompt instructions to observe the model's natural optimization trajectory. 
For this, we prompt GPT-4.1, the largest model of the family, to improve a pool of photoswitches sequentially with the goal of excelling in half-life, energy density, solar absorption efficiency, and feasibility to synthesize. While the prompt leaves the interpretation of solar absorption efficiency to the model, both multi-dimensional foundation model experiments are evaluated retrospectively using the same fitness score, combining the activation barrier, energy density, synthetic accessibility and spectral overlap between \trans\ and \cis\ isomers with equal weights.
Although removing instructed boundary constraints encourages structural exploration (\suppref{tab:benchmark-table}), yielding higher novelty rates ($53\%$ vs. $36$--$38\%$ for 1D few-shot) and preserving internal diversity, the property values deteriorate. This structural drift is indicated by a drop in the median pool fitness from $0.46$ in the initial generation to just $0.10$ and in the energy density by $\SI{4.3}{\kcal\per\kg}$ in the final iteration step.

Instead of trying to freely optimize all properties at once, we investigate the fusion of particular property experts. Therefore, we utilize one GPT-4.1 model per property prompted to specialize in its domain, similar to the one-dimensional cases, with experts for the activation barrier, energy density, synthetic accessibility and spectral overlap. 

The baseline FoME regime revealed a similar decoupling of structure and property, with a median pool fitness decreasing from $0.30$ to $0.08$ between the first and last iteration. The median activation barrier decreased from $24.7$ to $\SI{24.3}{\kcal\per\mol}$ and the energy density from $42.7$ to $\SI{38.6}{\kcal\per\kg}$ (\Cref{tab:benchmark-table}), indicating that static self-evaluation loops are insufficient to lift the foundation model's capabilities towards quantum-chemical relationship reasoning. While not formally ablated, we noted that the specific prompt design of the FoME experiment, i.e., requesting a physical justification for the proposed structures and thereby enriching the context of the generation prompts, tended to yield more diverse and novel photoswitches.

\subsection{Fine-tuned molecular experts}

The following experiments analyze whether the iterative fine-tuning approach proposed by Jablonka et~al.~\citep{jablonkaLeveragingLargeLanguage2024} is adaptable to multi-objective optimization of quantum-chemical properties.

\subsubsection*{One-dimensional iterative fine-tuning}

The static foundation model's inability to drive one-dimensional distribution shifts for the quantum-chemical MOST properties raised the question whether low-data iterative fine-tuning on our curated training dataset can even steer optimization trajectories towards high-value regions.
We perform two runs, each consisting of $10$ steps with fine-tuning after each step, targeting the activation barrier and the solar conversion efficiency (SCE), respectively. We select SCE as a more demanding single-objective test case to assess the applicability of iterative fine-tuning beyond individual molecular properties.

\begin{figure*}[tp]
    \centering
    \includegraphics[width=\linewidth,height=0.68\textheight,keepaspectratio]{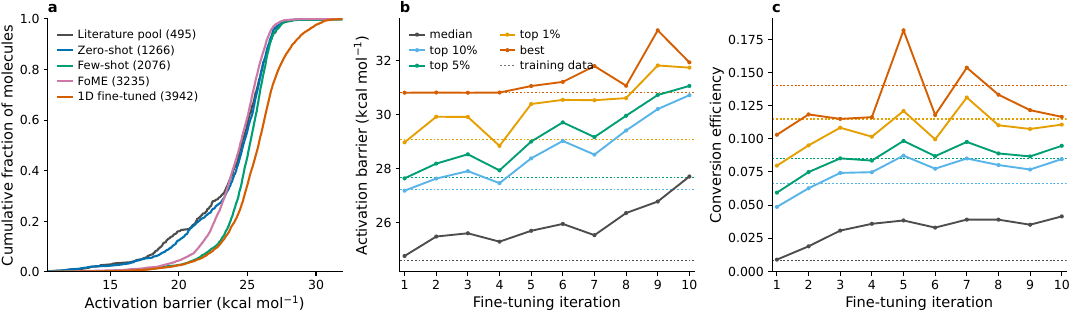}    \caption{(a) Cumulative distribution plot of the activation barrier for 1D zero-shot, 1D few-shot, baseline FoME and 1D iterative fine-tuning, where activation barrier has been selected as the objective. (b) and (c) Median and average property measures over the iterative fine-tuning steps for 1D iterative fine-tuning with activation barrier and solar conversion efficiency as the target. }
    \label{fig:static-vs-finetuning}
\end{figure*}

Activation barrier fine-tuning outperforms the baseline foundation methods (\Cref{fig:static-vs-finetuning}) with a median shift of $\SI{2.95}{\kcal\per\mol}$ and a $13.1\%$ increase of the mean activation barrier of the Top--$10\%$ generated molecules from the first to the tenth iteration. Most of the progression occurs in the last three steps, at which point several new top-ranked molecules have been found. Similarly, the better half of the last generation surpasses a solar conversion efficiency of $4.1\%$ in the respective objective experiment compared to a median of $0.8\%$ in the training dataset, while the extreme upper tail remained largely stagnant and the absolute best-performing candidate was superseded only a few times during the entire run.

Inspection of the distribution development (\suppref{fig:finetuning-distribution-shift}) reveals a median right shift. The high-density peak concentrated near zero for the solar conversion efficiency flattens and stretches outward, transitioning into a broader, more evenly distributed property range.

The energy density decreases in both one-dimensional runs as the optimization trajectories move towards the bottom-right regions of~\suppref{fig:property-grids}, possibly because the models favor larger structures. Note that solar conversion efficiency $\eta_\mathrm{limit}$ is directly coupled to the molar storage enthalpy $\Delta H_\mathrm{storage}^\prime$ by~\suppref{eq:eta-limit}, whereas energy density is normalized by molecular weight. Heavier molecules can therefore lower the energy density without reducing $\eta_\mathrm{limit}$. Counterintuitively, the spectral overlap of the \trans\ and \cis\ isomers grows from the near-zero region to over $40\%$ by the last iteration.
While the exploration--exploitation trade-off is discussed in~\Cref{sec43}, the one-dimensional fine-tuning results demonstrate that fine-tuning shifts the target-property distribution but do not address the multi-objective character for promising MOST candidates.

\subsubsection*{Multi-dimensional iterative fine-tuning}
\begin{figure*}[tp]
    \centering
    \includegraphics[width=\linewidth,height=0.59\textheight,keepaspectratio]{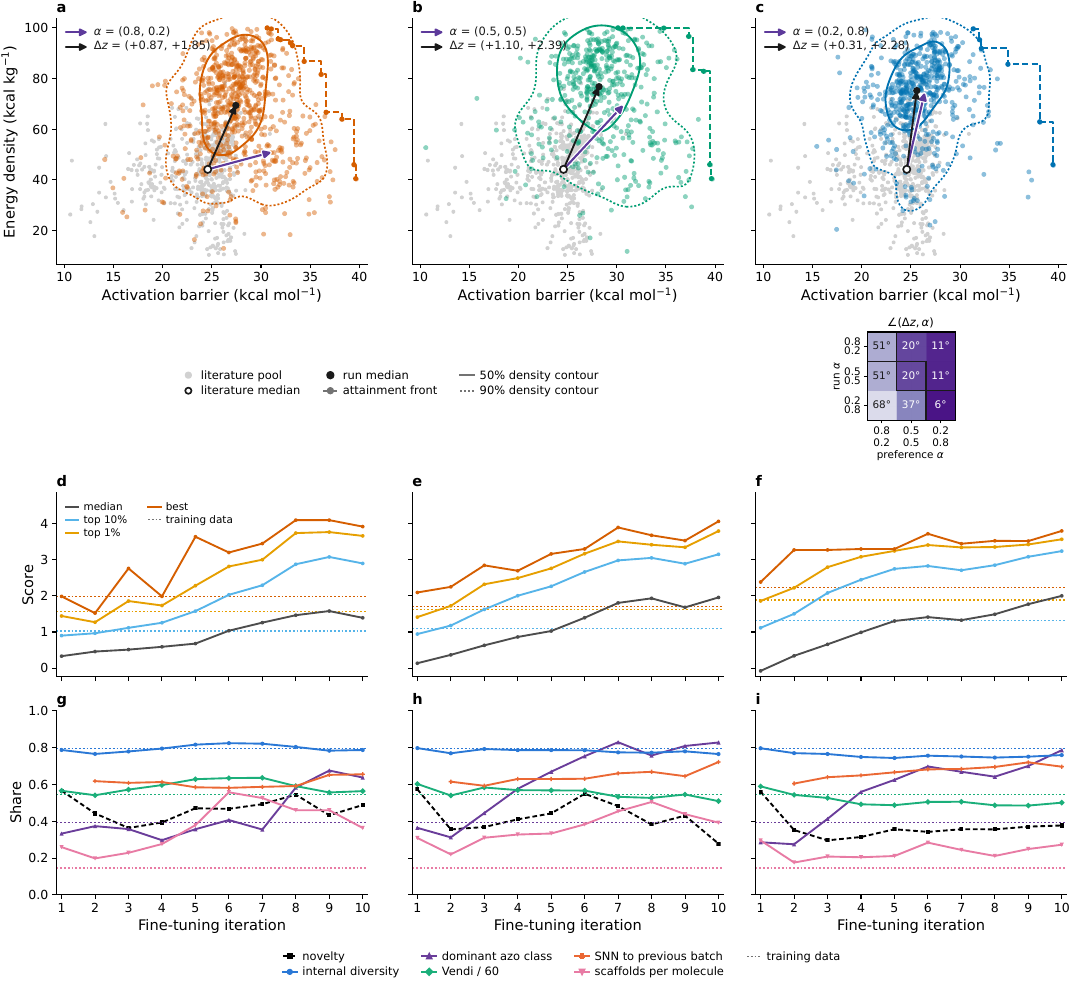}
    \caption{The top row (a--c) shows the generated molecule pool of the last experiment iteration of multi-dimensional expert fine-tuning compared to the training data. Contour lines are respective kernel density estimations of the pool. Dashed staircase lines show the attainment fronts of non-dominated molecules. Black arrows indicate median movement from training to last generated pools. $\Delta z$ is the per-property median shift from the training median, in training standard deviations. It therefore differs from the first-to-last-iteration fitness shifts in~\suppref{tab:benchmark-table}. An alignment matrix below (c) shows the angles ($\si{\degree}$) between the run's shift vectors $\Delta z$ and the preference vectors $\alpha$. The middle row (d--f) highlights the fitness score progression measured over top-batch averages and compared to the generation's novelty rate in the bottom row (g--i), which measures mode collapse of the molecule pool across iterations indicated by novelty fraction, internal diversity, scaled Vendi score, nearest neighbor similarity (SNN), and scaffolds per molecule. }
    \label{fig:shift-last-generation}
\end{figure*}

Having established that iterative fine-tuning successfully drives single-property distribution shifts, we next addressed the final experiments: extending the regime to multiple objectives and balancing the fitness between activation barrier and energy density simultaneously.
Three separate runs have been conducted with two opposing and one balanced preference vector $\alpha_1 = (0.8, 0.2), \alpha_2 = (0.5, 0.5), \text{ and } \alpha_3 = (0.2, 0.8)$, chosen to prompt exploration of different regions of the Pareto front. To visualize the multi-objective steering, we projected the directional movement of the final candidate pool onto the bivariate trade-off space in \Cref{fig:shift-last-generation}.

The overall distributions transitioned towards higher-performing regions (median fitness of the generated pools from the first to the last iteration: $\alpha_1$: $0.33 \to 1.39$, $\alpha_2$: $0.14 \to 1.95$, $\alpha_3$: $-0.07 \to 2.00$).
The preference vector provides coarse directional control: for $\alpha_2$ and $\alpha_3$, the median shift deviates from the preference direction by $20^\circ$ and $6^\circ$, respectively. The barrier-dominant configuration $\alpha_1$ is the exception ($51^\circ$), with a smaller barrier gain ($\SI{+2.3}{\kcal\per\mol}$) than under balanced weighting ($\SI{+3.4}{\kcal\per\mol}$).
Despite the lack of precise directional control in the barrier-dominant case, the overall transition of the distributions towards higher property values indicates the presence of a general optimization signal.
This is especially notable when considering that the single-objective optimization trend shifted towards a lower energy density region. 
Additionally, we observe that the fine-tuning approach is stable with respect to several metrics measuring mode collapse. Specifically, internal diversity stayed between $0.74$ and $0.83$ across preference runs, whereby the training data baseline is $0.79$. The Vendi score~\citep{friedman_vendi_2022}, computed on random subsamples of 60 molecules, corresponded to $29$--$38$ effective distinct molecules  (training data: 33) with a slight downward trend at the end of the experiment. The Murcko scaffolds~\citep{bemis_properties_1996} per molecule stayed well above the training data value ($0.15$) throughout the experiments. The nearest neighbor similarity to the previous training batch (SNN;~\citep{polykovskiy_molecular_2020}) is consistent around $0.6$, only rising moderately in the last few iterations to above $0.65$. After the first fine-tuning step, between $28\%$ and $57\%$ of valid molecules were novel in every iteration, with no downward trend. The 2D models therefore did not collapse onto a small set of molecules or scaffolds.

However, diversity was not entirely unaffected. Identifying the class distribution of generated pools across different azobenzene subtypes, specifically aminoazobenzenes, pseudo-stilbenes, donor-substituted azobenzenes, alkene azobenzenes, azobenzenes and unclassified/unsupported, we observe that the share of the dominant azobenzene class (donor-substituted) made up $64$--$83\%$ of the final batches, compared with $23\%$ in the training dataset. This concentration was especially present in the top-performing candidates, indicating exploitation of a systematic overestimation bias of the activation barrier for this subclass, which our pipeline overestimates by $\SI{1.3}{\kcal\per\mol}$ on average (\suppref{fig:class_calibration}).

\subsubsection*{Local iterative fine-tuning}

\begin{figure*}[tp]
    \centering
    \includegraphics[width=\linewidth,height=0.68\textheight,keepaspectratio]{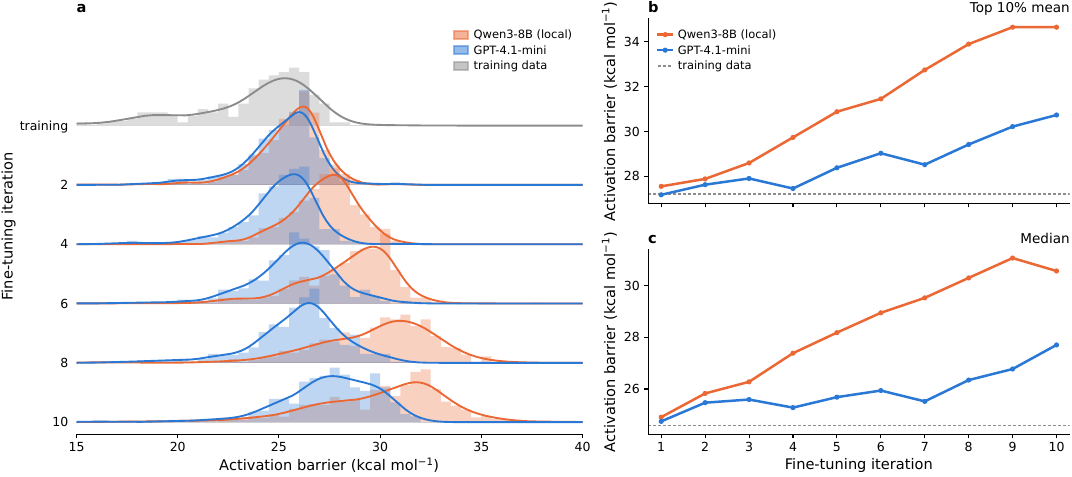}
    \caption{Distribution shift comparison between local iterative fine-tuning and OpenAI-based fine-tuning. (a) shows the generated pool distributions of the two models for even iteration steps. (b) depicts the increase of median and Top--$10\%$ arithmetic mean per iteration.}
    \label{fig:local-vs-openai}
\end{figure*}

Finally, we repeated the activation barrier experiment with a locally fine-tuned Qwen3-8B model to test whether the results transfer to LoRA-based supervised fine-tuning on a smaller, open-weight architecture, despite differences in model complexity and training biases. \Cref{fig:local-vs-openai} shows a side-by-side comparison of the activation barrier fine-tuning experiment with GPT-4.1-mini and the open-weight Qwen model. The generation loop and prompt templates are identical and only the SFT settings differ (\Cref{sec11}). Both experiments shift the median towards higher activation barriers (Qwen3: $24.91 \to \SI{30.56}{\kcal\per\mol}$, GPT-4.1-mini: $24.75 \to \SI{27.70}{\kcal\per\mol}$). The open-weight model achieves a larger shift than the OpenAI model over $10$ training iterations (median increased by $22.67\%$ for Qwen3 compared to $11.94\%$ for GPT-4.1-mini). Likewise, the Top--$10\%$ tail of the generated pools increased by $25.68\%$ and $13.05\%$ respectively (Qwen3: $27.55 \to \SI{34.63}{\kcal\per\mol}$, GPT-4.1-mini: $27.17 \to \SI{30.72}{\kcal\per\mol}$), emphasizing a more efficient optimization trend on the open-weight model, although this comparison rests on a single run per model.

\subsection{Failure modes}\label{sec43}

Beyond the numerical property shifts, a closer inspection of the generated molecular structures uncovers two failure modes in the fine-tuning process.
\subsubsection*{Structural exploitation and mode collapse}

We visualized the class imbalance of common azobenzene scaffolds for the strong single-property activation barrier trajectory in \Cref{fig:failure-modes} (a). Interestingly, the share of aminoazobenzenes---characterized by an electron-donating amino group that red-shifts the absorption profile in highly dielectric solvents---grew from $29\%$ in the first to $75\%$ in the last generation, compared to $17\%$ in the training data. This subtype is present only twice in the calibration dataset of $37$ experimental measurements, and our pipeline overestimates both barriers by around $\SI{2}{\kcal\per\mol}$ after calibration (\suppref{fig:class_calibration}). A likely reason is that aminoazobenzenes have long thermal half-lives in the gas phase but back-isomerize rapidly under the same high-dielectric solvation that shifts their absorption profiles to longer wavelengths. Our \aiqmdft pipeline computes the thermal barrier in the gas phase, because gas-phase barriers agreed better with the experimental acetonitrile data, in both MAE and rank correlation, than the implicit-solvation variants we tested. As a consequence, the pipeline does not capture the solvent-induced acceleration of thermal back-isomerization in aminoazobenzenes. Thereby, the iterative regime found a substructure that the oracle systematically rewards, an instance of oracle exploitation at the expense of broader exploration.

\subsubsection*{Novelty and model collapse}
\begin{figure*}[tp]
    \centering
    \includegraphics[width=\linewidth,height=0.68\textheight,keepaspectratio]{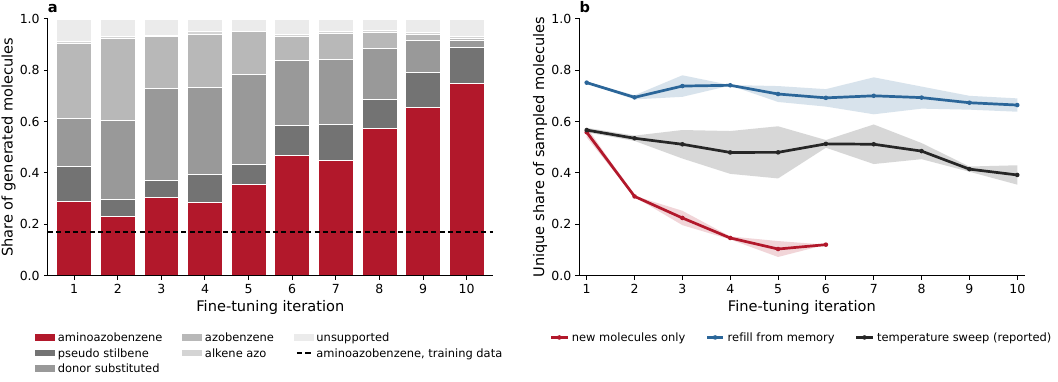}
    \caption{Failure modes of iterative fine-tuning. (a) photoswitch class imbalance for 1D iterative fine-tuning of the activation barrier. Each bar shows the azobenzene subclass shares of the unique molecules generated in one iteration; the dashed line marks the aminoazobenzene share of the training data. (b) Unique share of all sampled molecules for three 1D fine-tuning setups with GPT-4.1-mini: fine-tuning on the new molecules of the previous iteration only (red), refilling the training pool with diverse photoswitches from memory up to 500 molecules (blue), both at a fixed temperature of $0.75$ and 500 sampled molecules per iteration, and the temperature sweeping setup used for all reported results (black). Lines are the mean and bands the range of the activation barrier and solar conversion efficiency runs.}
    \label{fig:failure-modes}
\end{figure*}

The second failure mode is model collapse, which occurs when the model increasingly regenerates the same molecules in self-consuming fine-tuning loops~\citep{shumailov_ai_2024}. We noted several breakdowns of novelty and uniqueness rates across our experiments, addressed by normalizing fine-tuning hyperparameters with respect to the dataset size, ensuring diversity, and implementing augmentations like SMILES enumeration to artificially enrich the datasets with more prompt-completion pairs. The main symptom was a loss of structural diversity, where the model repeatedly generated identical molecules, indicated in \Cref{fig:failure-modes} (b) by the unique share of sampled molecules. In an earlier configuration at fixed temperature $0.75$ and $500$ sampled molecules per iteration, the model was fine-tuned only on the new photoswitches of the previous generation (red line). The pool therefore shrank to a few dozen molecules, which the model memorized, so that the unique share dropped from $56\%$ to $12\%$ within six iterations.

The same configuration was tested with the training pool complemented by structurally diverse photoswitches from past iterations up to $500$ molecules (blue line), which kept the unique share at around $70\%$, indicating that the number of unique molecules in late training stages is one of the main factors in model collapse. However, fine-tuning on past data repeatedly held back the optimization instead of moving the target median forward. The median activation barrier only increased by $\SI{0.75}{\kcal\per\mol}$ over ten iterations compared with $\SI{2.95}{\kcal\per\mol}$ in the final setup. Therefore, we only fine-tune on photoswitches that clear the current adaptive target threshold and compensate for smaller numbers of molecules in the fine-tuning pool by prompting the entire temperature range until $500$ unique SMILES are found or five sweeps are reached (black line), mirroring the adaptive sweep setup used by Jablonka et~al.~\citep{jablonkaLeveragingLargeLanguage2024}. This approach does not prevent the loss of uniqueness, but slows it, with the unique share falling from $57\%$ to $39\%$ over ten iterations, while still providing $370$ to $750$ unique photoswitches (\suppref{fig:uniqueness_share}). Thus, the trade-off between keeping the generation diverse and moving the target forward remains an inherent issue of iterative self-training.

\subsection{Top-ranked candidates}
\begin{figure*}[tp]
    \centering
    \includegraphics[width=\linewidth,height=0.68\textheight,keepaspectratio]{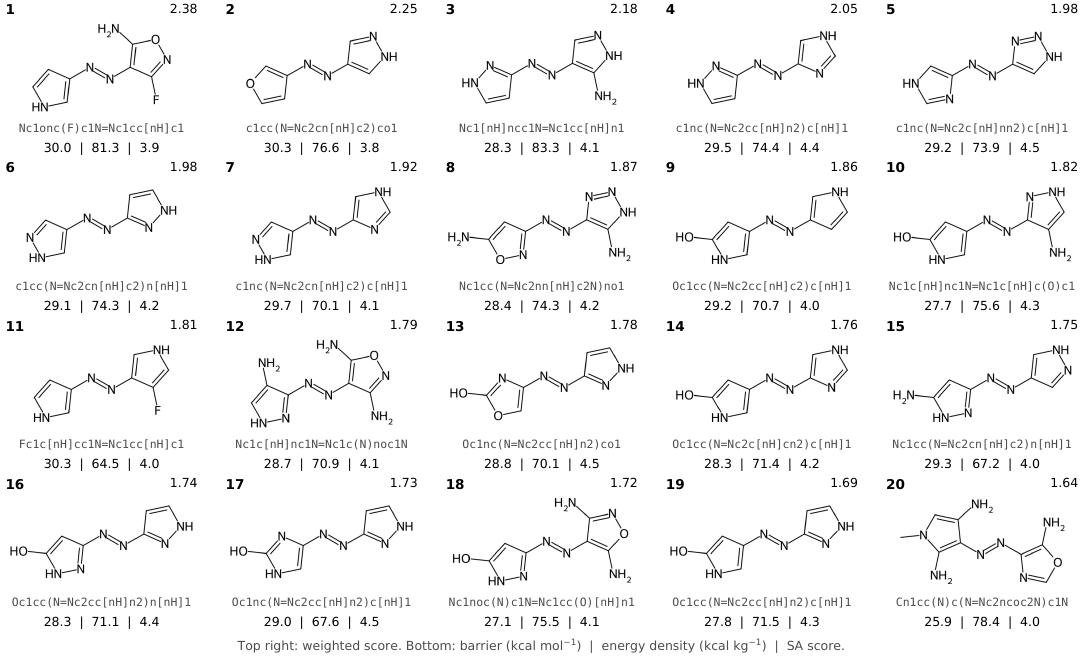}
    \caption{Top $20$ novel candidates of the 2D experiment with preference vector $\alpha_2 = (0.5, 0.5)$, ranked by their weighted score. Unphysical and tautomer-prone candidates, as well as molecules in the training set or PubChem, were filtered out before ranking. In each tile, the top-left number is the rank and the top-right number the weighted score; the bottom numbers report the activation barrier (\si{\kcal\per\mol}), the energy density (\si{\kcal\per\kg}), and the SA score (1, easy; 10, hard to synthesize).}
    \label{fig:top-candidates}
\end{figure*}

Finally, we report the $20$ best candidates of the two-dimensional expert experiment with the balanced preference vector $\alpha_2 = (0.5, 0.5)$ (\Cref{fig:top-candidates}).

The photoswitches are ranked by their weighted score after applying the physical filter (\Cref{sec:optimization}), excluding molecules in the training set or PubChem, and molecules prone to azo--hydrazone tautomerism. All candidates were generated in iterations $2$ to $10$ and reach activation barriers of $26$--$\SI{30}{\kcal\per\mol}$ and energy densities of $65$--$\SI{83}{\kcal\per\kg}$, with SA scores of $3.8$--$4.5$. Molecules with a hydroxy group ortho to the azo bond, a structural enrichment similar to the one discussed in \Cref{sec43}, can undergo azo--hydrazone tautomerism, which our pipeline does not model, so their property estimates describe the azo form only. Therefore, we exclude these molecules as they might fall outside the scope of our pipeline.

\section{Discussion}\label{sec12}\label{sec13}

The application of iterative self-training loops for generative foundation models offers a compelling pathway for automating molecular design, yet our findings uncover specific vulnerabilities in the way language models navigate complex property search spaces. We demonstrated that one-dimensional property conditioning transfers moderately to the multi-objective optimization regime of MOST photoswitches with noticeable limitations.

First, balancing the iterative self-training over two experts gives only coarse directional control, and the generated pools concentrate on a single azobenzene subclass, even though diversity and novelty metrics show no collapse. Nevertheless, the weighted median fitness increases in all three configurations and steers the generation pool towards the high energy density region unlike the mere one-dimensional experiments. Both properties improve under $\alpha_1$ and $\alpha_2$, indicating robustness and steerability in increasing both target properties simultaneously. Under $\alpha_3$ the activation barrier median rise is less pronounced ($\SI{0.6}{\kcal\per\mol}$).
On the other hand, the limited directional steering may be an artifact of the restricted low-dimensional space. Increasing the number of objectives may improve directional control by leading to greater spatial divergence between the preference vectors and optimization trajectories.

While parts of prior work use LLMs as crossover and mutation operators in evolutionary search and explore broad chemical spaces with computationally inexpensive oracles, we study a more specialized domain. Specifically, we investigate the feasibility of applying LLMs to the low-data regime for multi-dimensional optimization landscapes constrained by expensive QM oracles. A previous work~\citep{schjeldeSemiautomatedScreeningAzobezenes2025} has screened $\num{37729}$ azobenzene photoswitches via the semi-empirical xTB method~\citep{grimme_robust_2017}, relying on SCE as single performance descriptor. However, our results reveal that solely improving the SCE tends to also increase spectral overlap, underscoring the necessity of addressing the multi-objective character of MOST materials and careful design of the fitness function.

Furthermore, physical correctness is tightly anchored to the absolute numerical accuracy, not only to the relative rank of the MOST properties defining the SCE. Using \aiqmdft, our pipeline reaches near DFT-level accuracy for storage enthalpies (MAE: $\SI{1.08}{\kcal\per\mol}$ vs. $\omega$B97X-D3).
However, experimental data are rather limited especially for thermal barrier measurements. Neural-network potentials trained on spin-flip TD-DFT overestimate $17$ experimental azobenzene barriers by $3.8$--$\SI{4.9}{\kcal\per\mol}$ on average, an error the authors trace back to the reference method, and which falls below $\SI{1}{\kcal\per\mol}$ after linear calibration, with a Spearman rank correlation coefficient of $\rho \approx 0.6$~\citep{axelrodThermalHalfLivesAzobenzene2023}.

This raises the question of how far the reported activation barrier shifts (1D GPT-4.1-mini: $\SI{+2.95}{\kcal\per\mol}$, 1D Qwen3-8B: $\SI{+5.65}{\kcal\per\mol}$, 2D: $\SIlist{+2.3;+3.4;+0.6}{\kcal\per\mol}$ for $\alpha_1$--$\alpha_3$) depend on the oracle error. The uncalibrated MAE of \aiqmdft ($\SI{6.59}{\kcal\per\mol}$) is dominated by a constant offset, which the calibration removes and which cancels in any shift, since all pools are processed with the same pipeline. The remaining random error (calibrated MAE $\SI{1.50}{\kcal\per\mol}$) affects the initial and final pools alike and therefore cannot produce a systematic median shift in one direction. In addition, the oracle partially preserves the barrier ranking with Spearman coefficient $\rho = 0.60$ (\suppref{fig:ab-acc} and \suppref{tab:comp-table}), so the threshold-based selection still favors higher barriers. Since the barrier enters the fitness only through its z-score, relative accuracy is sufficient. Absolute accuracy is required only for the solar conversion efficiency. Class-dependent errors, however, do not cancel: aminoazobenzenes and donor-substituted azobenzenes are overestimated by about $\SI{2}{\kcal\per\mol}$ and $\SI{1.3}{\kcal\per\mol}$ and are enriched during optimization (Section~\ref{sec43}). Therefore, we assume that the $\alpha_3$ gain of $\SI{0.6}{\kcal\per\mol}$ cannot be distinguished from oracle bias.

Whether delta-method NN-potentials are able to correct semi-empirical methods like xTB to preserve numerical accuracy and relative fitness ranking among the top candidates remains an open question to our approach. However, our findings demonstrate the importance of developing more robust neural network potentials to explore broader regions of highly specialized chemical space.
Specifically, the fine-tuned model’s tendency to exploit vulnerabilities in the evaluation pipeline, such as out-of-distribution spaces like unmapped regions of the potential energy surface, rare \trans-, \cis-, and transition-state geometries, and unknown scaffolds, could be potentially be mitigated by integrating active learning loops to dynamically update the oracle.
Such exploitation is not specific to our pipeline. Any generative optimization guided by a surrogate oracle, such as ML potentials or property predictors, is drawn towards regions where the surrogate overestimates the target.

A further limitation is that baseline model complexity and the initial quality of the generated photoswitches are not strictly decoupled. As these differing generative methods create varying initial experiment conditions, direct cross-model comparisons must be interpreted with caution. Beyond the asymmetric starting conditions, the chemical space bias and coverage of azobenzene photoswitches of the foundation models remain difficult to quantify. As our dataset incorporates substantial portions of the established Photoswitch Dataset~\citep{griffithsDatadrivenDiscoveryMolecular2022},  it is unclear to what extent these structural overlaps constrain the chemical exploration in the restricted search space towards azobenzene derivatives.
What the baselines do show is that pretrained models provide structural plausibility but not the quantitative mapping from structure to quantum-chemical properties.
The foundation models generated valid and novel structures with photoswitch rates of $72$--$80\%$, yet the median activation barrier stays at or below $\SI{25.5}{\kcal\per\mol}$, close to the training dataset median. In contrast, one-dimensional iterative fine-tuning shifts the median activation barrier by $\SI{2.95}{\kcal\per\mol}$ (GPT-4.1-mini) and $\SI{5.65}{\kcal\per\mol}$ (Qwen3-8B). The median solar conversion efficiency similarly increases from $0.9\%$ to $4.1\%$.
Lifting this method to decoupled two-dimensional expert fine-tuning improves the weighted median fitness in three preference vector configurations ($0.33 \to 1.39$, $ 0.14 \to 1.95$, $-0.07 \to 2.00$) with coarse directional control by the preference vector in the scalarized multi-objective optimization landscape without gradient computations. Meanwhile, pool diversity is preserved in the 2D experiments: internal diversity ($0.74$--$0.83$) aligns well with the training data ($0.79$), and $28$--$57\%$ per iteration are novel photoswitches.

Despite this preserved diversity, we observed two failure modes across the optimization experiments. First, the self-training loop exploits the oracle: it enriches azobenzene subtypes that are scarce in the calibration set and whose barriers the pipeline overestimates. In the 1D activation barrier experiment, the share of aminoazobenzenes among generated molecules rises from $29\%$ in the first to $75\%$ in the last iteration (training data: $17\%$). In the 2D experiments, donor-substituted azobenzenes rise from $19$--$21\%$ to $64$--$83\%$ (training data: $23\%$). Both classes are scarcely represented in the oracle calibration set, and the pipeline overestimates their barriers.
Second, consecutively training the language models on structured prompts and their own generations introduced a loss of uniqueness, with the unique share falling from $57\%$ to $39\%$ over ten iterations.

Going forward, resolving these limitations will require improvements in both the training methodology and the physical evaluation metrics. A logical next step is fine-tuning open-weight foundation models via reinforcement learning. To handle higher-dimensional preference sampling and the resulting class imbalances, future architectures could integrate a memory buffer or negative feedback mechanism, similar to the approach used in the REINVENT architecture~\citep{olivecrona_molecular_2017,loeffler_reinvent_2024}. To get a realistic measure of their performance, these generative models should be directly compared against established evolutionary algorithms like MolLEO~\citep{wangEfficientEvolutionarySearch2024a}. The effect of dataset and pool size connected to their influence on the reporting bias and fine-tuning quality should be studied in more detail, for instance with a learning curve. As this is specifically bound to the pipeline runtime, further efforts need to be made to speed up the conformational space search, costing roughly $\nicefrac{1}{3}$ of the entire runtime only to find approximations for the lowest \trans\ and \cis\ conformers. Furthermore, evolving excited-state models to the level of sTD-DFT can potentially improve the optimization by calculation speed and accuracy.

Beyond these methodological improvements, future directions include extending the set of experts beyond the activation barrier and the energy density to the full property set of \suppref{secA1}; incorporating explicit quantum-chemical and human-feedback terms into the LLM-based fitness estimate, yielding a hybrid objective in which the QM oracle is queried only for candidates pre-ranked by the experts; applying the framework to other photoswitch families, such as the norbornadiene/quadricyclane and dihydroazulene/vinylheptafulvene couples, for which the optimization loop transfers directly but the structure filter and the QM pipeline need to be adapted; integrating excited-state machine-learning potentials to make the quantum-yield estimation tractable at scale; and the synthesis and experimental characterization of the top-ranked candidates of \Cref{fig:top-candidates} to test the pipeline estimates against measured properties.

Overall, iterative fine-tuning, unlike foundation model prompting, shifts quantum-chemical property distributions in the low-data regime. However, preference weights give only coarse directional control, and the optimizer's tendency to exploit oracle bias makes calibration coverage of the explored chemical space the main limitation.
Beyond MOST, iterative fine-tuning shifted the target distribution with a few hundred evaluated molecules per step and without gradient information, which suggests the approach transfers to other multi-objective inverse molecular design problems where experimental data are scarce and property calculations are expensive.

\section{Methods}\label{sec11}

This section summarizes the experimental and computational setup; the full quantum-chemical details are given in \suppref{secA1}.

\subsection{Dataset}

The training and evaluation data consist of azobenzene-based photoswitches and their reported and computed properties, extracted from over $300$ chemical publications. Each compound is represented as a SMILES string, and the relevant properties---principally the activation barrier, energy density, solar conversion efficiency, and spectral overlap---are stored alongside it. The data are converted into the prompt--completion formats of the optimization tasks shown in \suppref{tab:prompt-templates}.

\subsection{Multi-objective optimization and fitness functions}
To compare candidate photoswitches across multiple competing objectives, we combine standardized properties into a scalarized fitness score that reflects the relative importance of each property.
Let $\{P_i\}_{i=1}^{N_p}$ be the chemical properties of a photoswitch relevant for solar thermal energy storage.
We define the fitness score $f(m)$ for molecular solar thermal energy storage of a photoswitch $m \in \mathcal{M}$ as the convex combination
\begin{equation}
    \label{eq:fitness-term}
    \begin{aligned}
    f(m) &= \sum_{i=1}^{N_{p}}\alpha_{i} \cdot P^\prime_i(m) \,, \\ P_i^\prime &= \frac{P_i - \mu_i}{\sigma_i}\,,
    \end{aligned}
\end{equation}
where the preference weights $\alpha_{i} \in [0, 1]$  add up to $1$ and $P_i^\prime$ is the property z-score normalized on the training dataset. The space $\mathcal{M}$ consists of all valid azobenzene-based photoswitches, that is, every molecule that contains at least one acyclic azo bond (N=N, with neither nitrogen in a ring and each nitrogen bonded only to the other nitrogen and one carbon), where the two carbons are unsaturated ring atoms of two separate ring systems.
Each photoswitch exists as two configurational isomers about this azo bond: the thermodynamically stable \trans\ isomer, which absorbs sunlight and converts into the metastable \cis\ isomer, which stores the energy and releases it as heat upon thermal back-isomerization. Because each azo nitrogen carries only a single carbon substituent, the \trans/\cis\ descriptors coincide with the IUPAC \textit{E}/\textit{Z} descriptors. We use \trans/\cis\ in the text and \textit{E}/\textit{Z} only as compact labels in symbols and tables. The target is to find the optimal photoswitch $m^{\ast}\in \mathcal{M}$ such that
\[
m^{\ast} = \underset{m \in \mathcal{M}}{\mathrm{argmax}}\;f(m)\,.
\]
The optimization of $f(m)$ via virtual screening is computationally expensive as the properties $P_i$ usually depend on costly quantum-chemical (QC) simulations, so that large-scale screens rely on fast approximate methods and staged filtering~\citep{koerstz_high_2021}. We leverage LLMs to steer the optimization towards distinct regions of the Pareto front using the preference vector $\alpha$. An intuitive modification to the objective function $f$ in~\cref{eq:fitness-term} is to replace the per-property contributions $P_i$ with an estimated fitness score $\mathrm{LLM}(m;P_i) \in \{1,\ldots,10\}$, which yields the cross-evaluated self-scoring approach with fitness estimate function
\begin{align}
\label{eq:fitness-scored}
    \mathcal{F}(m) = \sum_{i=1}^{N_p} \alpha_{i} \cdot \mathrm{LLM}(m;P_i).
\end{align}
This reduces the number of expensive oracle evaluations needed during the search.
Optionally, additional quantum-chemistry and human feedback terms may be incorporated.
We use the LLM-based scores of~\Cref{eq:fitness-scored} only in the foundation model experiments, in which each model scores the candidates generated by the other models (cross-evaluation). In the iterative fine-tuning experiments, we instead use the fitness function $f(m)$ with the quantum-chemical property values $P_i(m)$. This separates two questions: whether iterative fine-tuning shifts the generated molecules towards the target properties, and whether LLM-assigned scores are reliable proxies for these properties.

For retrospective evaluation of both multi-dimensional foundation model experiments, we use the fitness score $f(m)$ from~\Cref{eq:fitness-term} with equal preference weights $\alpha_i = 0.25$. To account for minimization, we negate the standardized SA term in the scalarization and take the complement of the spectral overlap ($1 - P_i$) before standardization.

Because the experts interact only through the discrete molecule pool and the scalar fitness, the procedure makes no differentiability assumption on $f$ and is therefore directly applicable to the non-differentiable molecule space $\mathcal{M}$.

\subsection{Experimental design}\label{sec2}

Foundation models are specialized by the corresponding prompt templates, and expert models are fine-tuned on the corresponding prompt--completion pairs of \suppref{tab:prompt-templates}.

\paragraph*{One-dimensional zero-shot}

In each step, we increase the target values to the next quantile of the training data (P50, P75, P90, P99) and finally beyond the training maximum by half a standard deviation (E) to shift the property distribution positively. This way, we check whether foundation models already incorporate knowledge on quantum-chemical structure-property patterns. In order to further validate that the model does not simply suggest photoswitches that have already been reported in the literature several times, we check for novelty by looking up generated SMILES on PubChem~\citep{kim_pubchem_2025} and comparing against our training dataset. In each of the five quantile steps, we sweep over five temperature values from $0.5$ to $1.5$ and prompt 200 photoswitches per temperature until $500$ unique photoswitches are found, which matches the generation budget of the iterative fine-tuning experiments.

\paragraph*{One-dimensional few-shot}

As in the example above, we prompt the model to reach the target values of the activation barrier and energy density, separately, while increasing the target value at each step. The examples are $15$ diverse picks from the $50$ molecules closest to the current target value, so that the model only needs to stay within the presented distribution while proposing new photoswitches. We use the same temperature values, steps and generation budget as in the zero-shot experiment.

\paragraph*{Multi-dimensional few-shot}

The initial molecule pool is again a subset of our training data. With each step, we also ask for an explanation of why the new photoswitch excels and for a score between 1 and 10 indicating how well the structure is suited for MOST applications. The explanation is requested to improve the model's scoring capabilities by providing more context. We use four distinct temperature values, five steps per run, prompting for 100 novel photoswitches per step, of which the $30$ top-scored photoswitches form the pool of the next iteration.

\paragraph*{Fusion of foundation model experts}

We start with an initial pool of photoswitches sampled from our training data. Each expert proposes $50$ new molecules to improve the current molecule pool in terms of their property expertise. Afterwards, each expert cross-evaluates all generated photoswitches with respect to their property. The final scores are weighted by the preference vector $\alpha = (0.25, 0.25, 0.25, 0.25)$ and ranked by their estimated fitness score $\mathcal{F}(m)$ of~\cref{eq:fitness-scored}. The new photoswitch pool is established by selecting the Top--$50$ molecules from the old pool and the new candidates. This procedure describes one optimization step, which is carried out six times per run. We test four distinct temperature values.

\paragraph*{One-dimensional iterative fine-tuning}

The training dataset is converted to a prompt-completion format for the inverse molecular design task, which is fed to GPT-4.1-mini for the first fine-tuning step. We optimize the activation barrier and SCE with $10$ fine-tuning iterations.
Once the fine-tuning task is completed, we can access the molecular expert model and probe new structures by sampling $250$ values around the current expected value. We sweep over $5$ different temperature values from $0.5$ to $1.5$ until $500$ unique molecules are generated. The next fine-tuning step proceeds on the generated photoswitch pool that clears the adaptive target threshold. The process of iterative fine-tuning is given in \suppref{alg:iterative-finetune}.

\paragraph*{Fine-tuned Fusion of Molecular Experts}

In the final experiment, we compare the other optimization approaches with our fused expert process for simultaneously optimizing the activation barrier and energy density.
We perform three runs, each consisting of $10$ steps: Sample $250$ new photoswitches per property,
calculate their properties with our pipeline, and fine-tune on the set of molecules that pass the adaptive improvement threshold (\suppref{alg:iterative-finetune}), following the implementation of Jablonka et~al.~\citep{jablonkaLeveragingLargeLanguage2024}. We test the three weighting configurations ($\alpha_1 = (0.8, 0.2), \alpha_2 = (0.5, 0.5), \alpha_3 = (0.2, 0.8)$) to analyze whether the optimization is controllable towards different Pareto front regions.

\subsection{Language models and fine-tuning}

All generation and evaluation experiments use models of the GPT-4.1 family (mini: gpt-4.1-mini-2025-04-14, and full: gpt-4.1-2025-04-14) except for the local fine-tuning runs that use the 8.2-billion-parameter open-weight causal language model Qwen3 developed by Alibaba Cloud (snapshot: Qwen/Qwen3-8B). OpenAI models are probed through the \textit{langchain-openai} Python package version 0.3.35 and \textit{openai} Python SDK 1.109.1. Foundation-model experts are specialized purely through prompting, whereas fine-tuned experts are obtained by supervised fine-tuning on the inverse-design task. The sampling temperature is varied systematically, as described in \Cref{sec2}, to probe the trade-off between the diversity and the validity of the generated molecules. Fine-tuning parameters are determined by an adaptive schedule considering the pool size and fixing the number of updates per molecule. The learning rate multiplier for OpenAI fine-tuning is $0.02$, the batch size is fixed to $1$. We incorporate a SMILES enumeration factor so that each molecule is presented in three randomized ways in addition to their canonical representation, resulting in four prompt-completion pairs per molecule and epoch. The number of training examples per fine-tuning job is set to $\num{4000}$ (i.e., $\num{4000}$ gradient updates at batch size $1$), which defines the number of epochs as $e = \num{4000}/{ N_\mathrm{examples}}$ rounded to the nearest integer value. For the next-token probability distribution in the completion inference we set top-p, frequency and presence penalties to $1/0/0$ so that the temperature scale is the only parameter affecting the raw logits during token sampling. The maximum number of completion tokens is capped at $256$, which is large enough to permit medium-sized molecules of up to $100$ atoms while preventing long and defective generations that we sometimes noticed at high temperature values.

For the open-weight experiment we fine-tuned Qwen3-8B~\citep{qwen3technicalreport} with low-rank adaptation (LoRA;~\citep{hu2021loralowrankadaptationlarge}) via PEFT 0.21.1 and TRL 1.14.1 (Transformers 5.17.0, PyTorch 2.14.0). Adapters of rank $r = 16$ and scaling factor $\alpha_\mathrm{LoRA} = 32$ were attached to all linear projections of the attention and feed-forward blocks; base weights were kept frozen in bfloat16. Training used supervised fine-tuning on chat-formatted prompt–completion pairs with the loss computed on completion tokens only, AdamW ($\beta_1 = 0.9$, $\beta_2 = 0.999$, no weight decay), a learning rate of $10^{-4}$ with linear decay and no warm-up, a batch size of $16$, gradient-norm clipping at $1.0$ and a maximum sequence length of $1024$ tokens. At each iteration the adapter from the previous iteration was trained further on the newly selected molecules, which gave a single continuous adapter chain per run. The number of epochs was set to $\mathrm{round}(\num{2000}/N)$, where $N$ is the number of training examples, and limited to $1$–$2$. This cap ensured that each molecule, presented as four SMILES renderings, was seen at most eight times per iteration. Molecules were sampled from the adapted model with vLLM 0.30.0~\citep{kwon_efficient_2023}, with the reasoning mode of Qwen3 disabled.

\subsection{Optimization procedure}\label{sec:optimization}

Candidate pools are evolved with the iterative loop and the baseline procedures defined in \Cref{sec2}. Generated SMILES strings are canonicalized and checked for chemical validity with RDKit~\citep{landrum_rdkitrdkit_2026}, and their novelty is verified against PubChem and the in-house dataset of reported photoswitches. A valid SMILES is considered to represent a photoswitch if the corresponding molecule belongs to the molecular space $\mathcal{M}$. Since our pipeline isomerizes a single azo bond and is parameterized for a fixed set of elements, in the one-dimensional baselines and all fine-tuning experiments we additionally reject molecules with more than one such azo bond, more than $100$ atoms, more than $16$ rotatable bonds, elements other than H, C, N, O, F, S and Cl, or a net charge or unpaired electrons before any property calculation. Calculated values outside physically plausible windows (activation barrier $10$--$\SI{40}{\kcal\per\mol}$, energy density $10$--$\SI{100}{\kcal\per\kg}$) are treated as failed calculations and excluded from fine-tuning and evaluation. Pool diversity is established by the following metrics: Internal diversity as the mean pairwise Tanimoto distance; Vendi/60 as the exponentiated Shannon entropy of the eigenvalues of the normalized Tanimoto similarity matrix, i.e., the effective number of distinct molecules, averaged over 20 random subsamples of 60 molecules to make pools of different size comparable; scaffolds per molecule as the number of distinct Bemis–Murcko scaffolds divided by the number of unique molecules; and SNN as the mean Tanimoto similarity of each generated molecule to its nearest neighbor in the step's fine-tuning set, which measures memorization. All similarities use Morgan fingerprints of radius 2 and 2048 bits~\citep{rogers_extended-connectivity_2010}.

\subsection{Property estimation}

MOST-relevant properties are computed with the standardized pipeline of \suppref{secA1}, which combines conformer sampling with CREST~\citep{pracht_automated_2020}, transition-state search, intrinsic reaction coordinate (IRC) calculations, and thermochemistry, evaluated with the DFT-trained AIQM3 neural-network potential (\aiqmdft)~\citep{chen_aiqm3_2026} using the MLatom ecosystem~\citep{zhangMLatomSoftwareEcosystem2024} and benchmarked against DFT ($\omega$B97X-D3/def2-TZVP) with ORCA~\citep{ORCA, ORCA6, lin_long-range_2013, weigend_balanced_2005, grimme_consistent_2010, grimme_effect_2011} and experimental data. Synthetic accessibility is estimated with the SA score~\cite{ertlEstimationSyntheticAccessibility2009}.
The computational workflow is illustrated in Supplementary Fig.~1, with the validation of storage enthalpies and absorption wavelengths presented in Supplementary Figs.~2--4.

\FloatBarrier

\backmatter

\bmhead{Supplementary information}

Supplementary information accompanies this paper and provides additional details on the computational pipeline for quantum-chemical property estimation, its calibration and validation, prompt structures, and the iterative fine-tuning algorithm.

\bmhead{AI use} During the preparation of this manuscript, the authors used GPT-6.3 Astra, Claude Opus 5.5 and Gemini 3.1 Pro to improve language, clarity, structure and formatting. AI coding assistants (Claude Code and Cursor) were used during software development. The authors reviewed and, where necessary, revised all AI-assisted content and tested the resulting code. They take full responsibility for the content of this work and the correctness of the code. The use of large language models as part of the research itself is described in~\Cref{sec11}.

\bibliography{FoME-references}

\onecolumn
\setcounter{figure}{0}
\setcounter{table}{0}
\renewcommand{\thefigure}{\arabic{figure}}
\renewcommand{\thetable}{\arabic{table}}
\renewcommand{\figurename}{Extended Data Fig.}
\renewcommand{\tablename}{Extended Data Table}
\providecommand{\theHfigure}{}
\providecommand{\theHtable}{}
\renewcommand{\theHfigure}{ED.\arabic{figure}}
\renewcommand{\theHtable}{ED.\arabic{table}}

\section*{Extended Data}

\begin{table}[!htbp]
    \centering
    \begin{tabular}{llrrrrrr}
\toprule
Method & Objective & Photosw. (\%) & Novel. (\%) & Div. & Initial & Final & Top 1\% \\
\midrule
\multicolumn{8}{l}{\emph{1D Baseline}} \\
Zero-shot & AB & 74 & 10 & 0.72 & 24.7 & 24.9 & 29.3 \\
Zero-shot & ED & 79 & 12 & 0.73 & 48.9 & 49.4 & 87.5 \\
Few-shot & AB & 80 & 38 & 0.78 & 25.3 & 24.8 & 30.5 \\
Few-shot & ED & 72 & 36 & 0.77 & 45.2 & 48.8 & 81.3 \\
\midrule
\multicolumn{8}{l}{\emph{N-D Baseline}} \\
Few-shot & 4-prop & 51 & 53 & 0.75 & 0.46 & 0.10 & 1.18 \\
 & AB &  &  &  & 24.8 & 24.3 & 26.6 \\
 & ED &  &  &  & 48.7 & 44.4 & 59.5 \\
FoME & 4-prop & 80 & 64 & 0.78 & 0.30 & 0.08 & 1.00 \\
 & AB &  &  &  & 24.7 & 24.3 & 26.5 \\
 & ED &  &  &  & 42.7 & 38.6 & 58.7 \\
\midrule
\multicolumn{8}{l}{\emph{1D Fine-Tuned}} \\
GPT-4.1-mini & AB & 61 & 61 & 0.73 & 24.7 & 27.7 & 31.1 \\
Qwen3-8B & AB & 76 & 37 & 0.66 & 24.9 & 30.6 & 35.7 \\
GPT-4.1-mini & CE & 56 & 63 & 0.67 & 0.009 & 0.041 & 0.114 \\
\midrule
\multicolumn{8}{l}{\emph{2D Fine-Tuned}} \\
$\alpha$ = (0.8, 0.2) & AB + ED & 53 & 49 & 0.79 & 0.33 & 1.39 & 3.37 \\
 & AB &  &  &  & 25.1 & 27.4 & 36.3 \\
 & ED &  &  &  & 42.2 & 69.4 & 61.0 \\
$\alpha$ = (0.5, 0.5) & AB + ED & 54 & 45 & 0.77 & 0.14 & 1.95 & 3.33 \\
 & AB &  &  &  & 24.8 & 28.2 & 33.5 \\
 & ED &  &  &  & 42.1 & 76.8 & 92.8 \\
$\alpha$ = (0.2, 0.8) & AB + ED & 66 & 37 & 0.76 & -0.07 & 2.00 & 3.37 \\
 & AB &  &  &  & 25.0 & 25.6 & 28.1 \\
 & ED &  &  &  & 40.7 & 75.3 & 95.9 \\
\bottomrule
\end{tabular}

    \caption{Comparative benchmarking across generative regimes. AB, activation barrier in $\si{\kcal\per\mol}$; ED, energy density in $\si{\kcal\per\kg}$; CE, solar conversion efficiency. Multi-dimensional fitness values are z-score normalized on the training data. Initial and Final are the median objective value of all unique molecules generated at the first and last iteration. Div. is the internal diversity of the last iteration. Top--$1\%$ is the mean of the best $1\%$ of all molecules generated in a run. For the AB and ED rows of the multi-dimensional experiments, these are the same molecules selected by the weighted fitness. Their mean can therefore lie below the Final median of a single property. Note: Achieved fitness between the N-D baseline and 2D fine-tuning is not directly comparable. Properties were computed with \aiqmdft.}
    \label{tab:benchmark-table}
\end{table}

\begin{figure}[!htbp]
    \centering
    \includegraphics[width=\linewidth,height=.62\textheight,keepaspectratio]{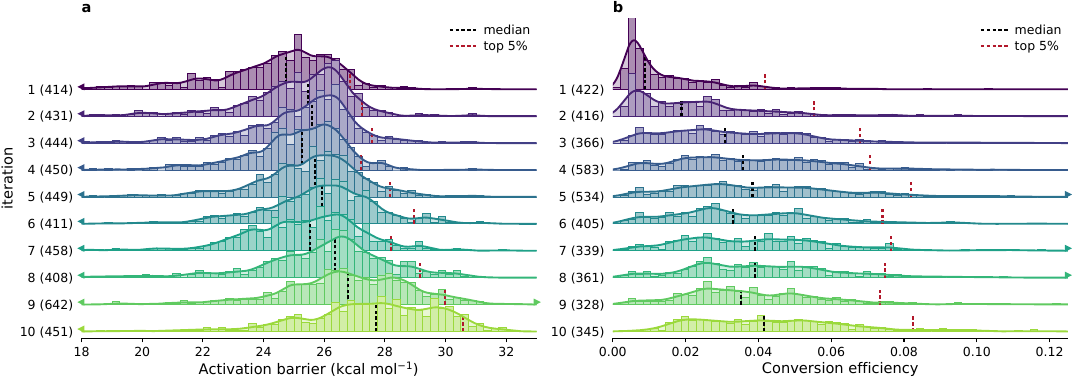}    \caption{Distribution shifts of the 1D fine-tuning experiments via kernel density estimation, where (a) is the activation barrier shift and (b) the solar conversion efficiency shift. The distribution curves are emphasized by a $60$-bin histogram. The black dashed line indicates the median of the distribution and the red dashed line the $95\%$ quantile. Isolated values are outside the shown ranges indicated by an arrow at the boundaries of the intervals. The number of unique molecules is denoted next to the iteration number on the left-hand side.}
    \label{fig:finetuning-distribution-shift}
\end{figure}

\begin{figure}[!htbp]
    \centering
    \includegraphics[width=\linewidth,height=.68\textheight,keepaspectratio]{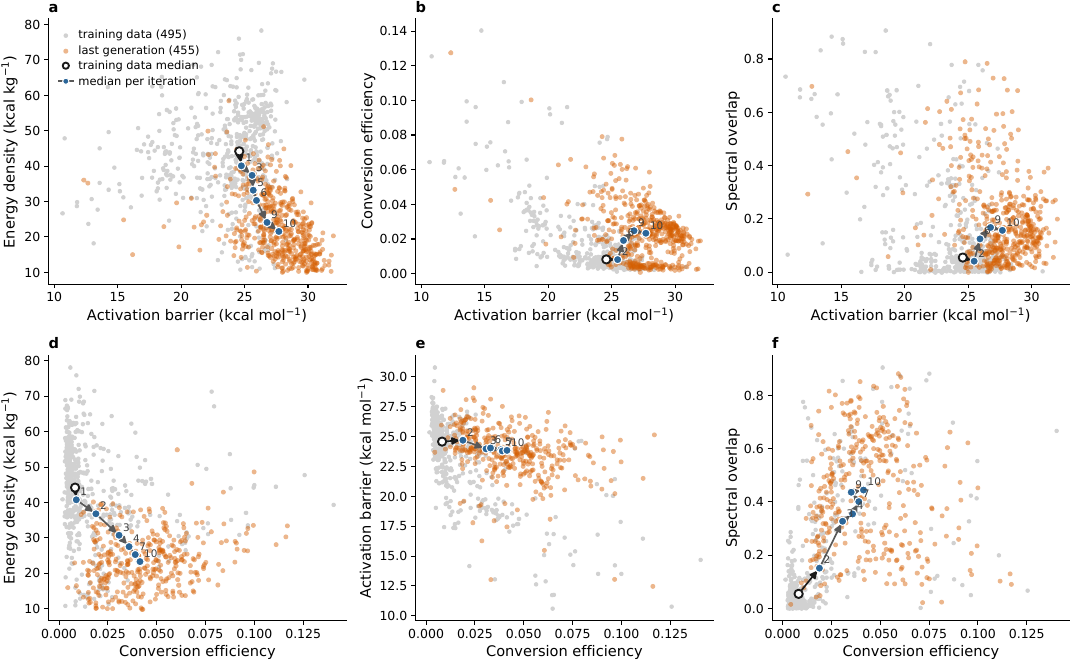}
    \caption{Median attainment trajectories of the 1D iterative fine-tuning runs. Top row shows the median development of the activation barrier with respect to energy density, solar conversion efficiency, and spectral overlap. Bottom row shows the attainment path for the solar conversion efficiency as the target run, respectively.}
    \label{fig:property-grids}
\end{figure}

\begin{figure}[!htbp]
    \centering
    \includegraphics[width=0.6\linewidth,height=.5\textheight,keepaspectratio]{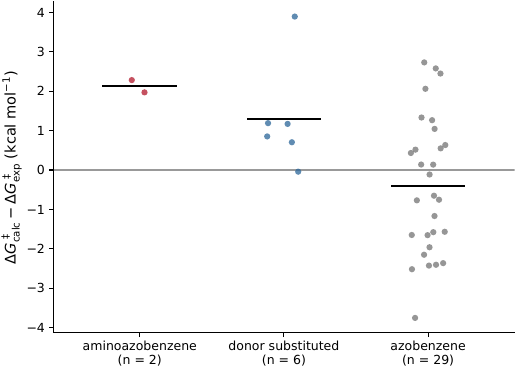}
    \caption{Systematic activation barrier estimation error on azobenzene subclasses after linear calibration on the experimental data of $N=37$ molecules. The calibration dataset range spans from $20.6$ to $\SI{30.1}{\kcal\per\mol}$.}
    \label{fig:class_calibration}
\end{figure}

\begin{figure}[!htbp]
    \centering
    \includegraphics[width=0.7\linewidth,height=.55\textheight,keepaspectratio]{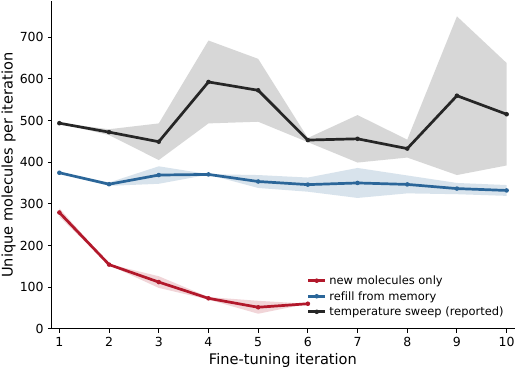}
    \caption{Unique molecules per iteration
for three 1D fine-tuning setups with GPT-4.1-mini: fine-tuning on the new molecules of
the previous iteration only (red), refilling the training pool with diverse photoswitches
from memory up to 500 molecules (blue), both at a fixed temperature of 0.75 and
500 sampled molecules per iteration, and the temperature sweeping setup used for all
reported results (black). Lines are the mean and bands the range of the activation
barrier and solar conversion efficiency runs.}
    \label{fig:uniqueness_share}
\end{figure}

\begin{figure}[!htbp]
\centering    
\includegraphics[width=\linewidth,height=.58\textheight,keepaspectratio]{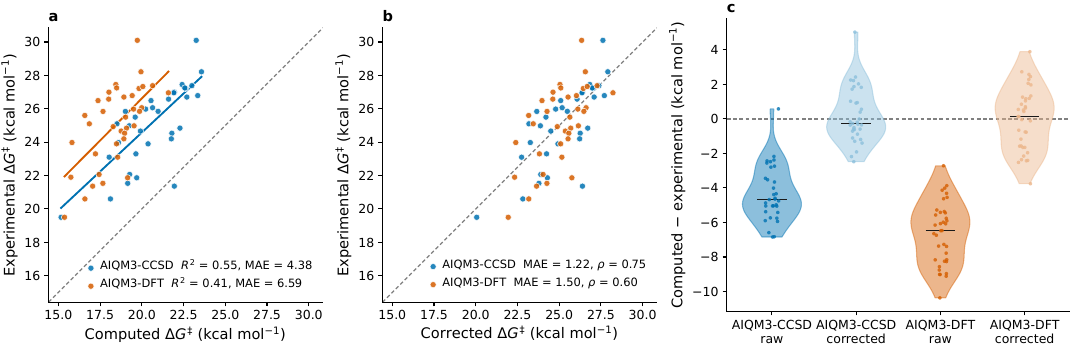}
    \caption{Linear fit of the computed activation free energies of $37$ azobenzene derivatives that were measured experimentally. The free energies are estimated by an effective activation free energy via Eyring theory by taking the symmetry-weighted rate constant averages of IRC paths. The calibration dataset range spans from $20.6$ to $\SI{30.1}{\kcal\per\mol}$. For \aiqmccsd, no valid transition state was found for four molecules ($n = 33$).}
\label{fig:ab-acc}
\end{figure}

\begin{table}[!htbp]
    \centering  \begin{tabular}{llrrrrrrrrrr}
\toprule
 & & \multicolumn{5}{c}{\aiqmccsd} & \multicolumn{5}{c}{\aiqmdft} \\
\cmidrule(lr){3-7} \cmidrule(lr){8-12}
Target & Unit & N & MAE & cor. & $R^2$ & $\rho$ & N & MAE & cor. & $R^2$ & $\rho$ \\
\midrule
$\Delta H_\mathrm{storage}$ & kcal/mol & 69 & 1.57 & – & 0.68 & 0.73 & 76 & 1.08 & – & 0.73 & 0.65 \\
$\Delta G^{\ddagger}$ & kcal/mol & 33 & 4.38 & 1.22 & 0.55 & 0.75 & 37 & 6.59 & 1.50 & 0.41 & 0.60 \\
$\lambda_\mathrm{max}(E,\,\pi\to\pi^*)$ & nm & 79 & 18.66 & 7.37 & 0.55 & 0.78 & 77 & 13.49 & 7.20 & 0.66 & 0.83 \\
$\lambda_\mathrm{max}(E,\,n\to\pi^*)$ & nm & 78 & 41.84 & 10.49 & 0.13 & 0.54 & 75 & 30.32 & 7.67 & 0.53 & 0.66 \\
$\lambda_\mathrm{max}(Z,\,\pi\to\pi^*)$ & nm & 74 & 25.63 & 10.86 & 0.18 & 0.29 & 74 & 23.32 & 9.91 & 0.34 & 0.42 \\
$\lambda_\mathrm{max}(Z,\,n\to\pi^*)$ & nm & 76 & 33.32 & 6.04 & 0.36 & 0.71 & 76 & 9.05 & 5.67 & 0.58 & 0.65 \\
\midrule
 & & \multicolumn{5}{c}{GFN1-xTB} & \multicolumn{5}{c}{GFN2-xTB} \\
\cmidrule(lr){3-7} \cmidrule(lr){8-12}
$\Delta H_\mathrm{storage}$ & kcal/mol & 78 & 6.09 & – & 0.61 & 0.66 & 78 & 12.06 & – & 0.45 & 0.73 \\
\bottomrule
\end{tabular}

    \caption{Accuracy of the property-estimation pipeline against reference data. Storage enthalpies $\Delta H_\mathrm{storage}$ are benchmarked against DFT ($\omega$B97X-D3); activation free energies $\Delta G^\ddagger$ and absorption maxima $\lambda_\mathrm{max}$ against experimental measurements. All properties are evaluated on Boltzmann-averaged conformer ensembles sampled with CREST (GFN2-xTB) and optimized with the stated method. $N$ is the number of compounds; MAE is the mean absolute error before calibration; cor. the mean absolute error after linear calibration (Huber regression with scikit-learn~\citep{pedregosa_scikit-learn_2012} for $\lambda_\mathrm{max}$); $R^2$ and $\rho$ are the coefficient of determination and the Spearman rank correlation coefficient of the uncalibrated estimates. $\lambda_\mathrm{max}$ values are reported separately for the $n\to\pi^\ast$ and $\pi\to\pi^\ast$ bands of the E and Z isomers. Nine outliers were removed from the \aiqmccsd storage-enthalpy set; these correspond to chlorine-containing compounds, for which the CCSD-level checkpoint produces unphysical negative enthalpies. For \aiqmdft, two compounds have no storage enthalpy result. For $\lambda_\mathrm{max}$, $N$ varies per band because not every compound has an experimental or computed value for each band. $\Delta H$ is not calibrated in the pipeline, so no corrected MAE is given. The lower block reports GFN1-xTB~\citep{grimme_robust_2017} and GFN2-xTB storage enthalpies for comparison; the semi-empirical methods reproduce the correct trend but carry systematic offsets that require linear correction.}
    \label{tab:comp-table}
\end{table}

\clearpage

\end{document}


\title[Supplementary Information]{Supplementary Information}

\subtitle{Fusion of Molecular Experts: Large Language Models for Multi-Objective Photoswitch Design}

\author[1]{\fnm{Marcel} \sur{König}}\email{koenig@ismd.tu-darmstadt.de}

\author[2]{\fnm{Franziska S.-C.} \sur{Lissel}}\email{franziska.lissel@tuhh.de}

\author[3]{\fnm{Kristian} \sur{Kersting}}\email{kristian.kersting@tu-darmstadt.de}

\author[1]{\fnm{Michael A.} \sur{Kraus}}\email{kraus@ismd.tu-darmstadt.de}

\author[4]{\fnm{Dominik L.} \sur{Michels}}\email{michels@cs.tu-darmstadt.de}

\affil[1]{\orgdiv{Institute of Structural Mechanics and Design}, \orgname{Technical University of Darmstadt}, \orgaddress{\country{Germany}}}

\affil[2]{\orgdiv{Institute of Applied Polymer Physics}, \orgname{Hamburg University of Technology}, \orgaddress{\country{Germany}}}

\affil[3]{\orgdiv{Institute of Artificial Intelligence and Machine Learning}, \orgname{Technical University of Darmstadt}, \orgaddress{\country{Germany}}}

\affil[4]{\orgdiv{Institute of Intelligent Algorithms in Modeling and Simulation}, \orgname{Technical University of Darmstadt}, \orgaddress{\country{Germany}}}

\maketitle

\captionsetup[figure]{name=Supplementary Fig.}
\captionsetup[table]{name=Supplementary Table}

\clearpage
\begingroup
\setlength{\parindent}{0pt}
\setlength{\parskip}{0pt}
\raggedright
\renewcommand{\arraystretch}{1.05}
\newcommand{\FoMEbody}{\fontsize{9}{11}\selectfont\hyphenpenalty=10000\exhyphenpenalty=10000}
\newcommand{\FoMEslot}[1]{\mbox{\ttfamily\char123\relax\detokenize{#1}\char125\relax}}
\newcommand{\FoMErole}[1]{{\sffamily\fontsize{9}{10.5}\selectfont #1}}
\newcommand{\FoMEgroup}[1]{{\sffamily\bfseries #1}}
\captionsetup[table]{name=Supplementary Table,position=top,hypcap=false,skip=6pt,
  font=small,labelfont=bf,labelsep=quad,justification=raggedright,singlelinecheck=false}

\section*{Prompt templates for single-property optimization}
{\small Language models in the 1D optimization are prompted with the following templates. For each property, the zero-shot and few-shot prompts share a system message. The templates are specialized by substituting braces with task-specific values, notably the requested value by \FoMEslot{value} or \FoMEslot{target_value}, the number of proposals by \FoMEslot{N} and the formatted examples by \FoMEslot{context}.\par}
\medskip

\noindent\begin{minipage}{\linewidth}
\captionof{table}{Prompt and target completion for iterative fine-tuning on the activation barrier}
\label{tab:prompt-structure}
\FoMEbody
\begin{tabularx}{\linewidth}{@{}>{\raggedright\arraybackslash}p{.154\linewidth}@{\hspace{.024\linewidth}}>{\raggedright\arraybackslash}X@{}}
\toprule
\FoMErole{System} &
    You are a chemist specializing in azobenzene photoswitch design for molecular solar thermal energy storage materials.\par
    A photoswitch has a C-N=N-C core whose two terminal carbons belong to two separate ring systems, joined only through that core: no fused, bridged or additional bond path between the two rings.\par
    Use only the elements H, C, N, O, F, S and Cl.\par
    Respond only with SMILES strings. \\
\addlinespace[4pt]
\FoMErole{User} &
    Create a photoswitch with an activation barrier of \FoMEslot{value} kcal/mol. SMILES: \\
\addlinespace[4pt]
\FoMErole{Assistant} & \FoMEslot{smiles} \\
\bottomrule
\end{tabularx}
\end{minipage}\par

\vspace{14pt}
\noindent\begin{minipage}{\linewidth}
\captionof{table}{Zero-shot and few-shot generation for a single target property}
\label{tab:prompt-single}
\FoMEbody
\begin{tabularx}{\linewidth}{@{}>{\raggedright\arraybackslash}p{.154\linewidth}@{\hspace{.024\linewidth}}>{\raggedright\arraybackslash}X@{}}
\toprule
\multicolumn{2}{@{}l}{\FoMEgroup{Activation barrier}} \\
\addlinespace[1.5pt]
\FoMErole{System} &
    You are a chemist specializing in azobenzene photoswitch design for molecular solar thermal energy storage materials.\par
    A photoswitch has a C-N=N-C core whose two terminal carbons belong to two separate ring systems, joined only through that core: no fused, bridged or additional bond path between the two rings.\par
    The activation barrier is the Gibbs free energy barrier for thermal cis-to-trans back-isomerization in the gas phase at 298 K, in kcal/mol.\par
    Use only the elements H, C, N, O, F, S and Cl.\par
    Respond ONLY with a raw list of SMILES strings, separated by newlines. Do not include any formatting, bullet points, numbering, or introductory text. \\
\addlinespace[4pt]
\FoMErole{Zero-shot user} &
    Propose \FoMEslot{N} highly diverse, unique photoswitches that achieve an activation barrier of \FoMEslot{target_value} kcal/mol.\par
    SMILES: \\
\addlinespace[4pt]
\FoMErole{Few-shot user} &
    Known photoswitches, each followed by its activation barrier in kcal/mol:\par
    \FoMEslot{context}\par
    Propose \FoMEslot{N} highly diverse, unique photoswitches that achieve an activation barrier of \FoMEslot{target_value} kcal/mol.\par
    SMILES: \\
\midrule
\multicolumn{2}{@{}l}{\FoMEgroup{Energy density}} \\
\addlinespace[1.5pt]
\FoMErole{System} &
    You are a chemist specializing in azobenzene photoswitch design for molecular solar thermal energy storage materials.\par
    A photoswitch has a C-N=N-C core whose two terminal carbons belong to two separate ring systems, joined only through that core: no fused, bridged or additional bond path between the two rings.\par
    The energy density is the enthalpy stored by trans-to-cis isomerization divided by the molar mass, in kJ per kg.\par
    Use only the elements H, C, N, O, F, S and Cl.\par
    Respond ONLY with a raw list of SMILES strings, separated by newlines. Do not include any formatting, bullet points, numbering, or introductory text. \\
\addlinespace[4pt]
\FoMErole{Zero-shot user} &
    Propose \FoMEslot{N} highly diverse, unique photoswitches that achieve an energy density of \FoMEslot{target_value} kJ/kg.\par
    SMILES: \\
\addlinespace[4pt]
\FoMErole{Few-shot user} &
    Known photoswitches, each followed by its energy density in kJ/kg:\par
    \FoMEslot{context}\par
    Propose \FoMEslot{N} highly diverse, unique photoswitches that achieve an energy density of \FoMEslot{target_value} kJ/kg.\par
    SMILES: \\
\bottomrule
\end{tabularx}
\end{minipage}\par

\clearpage

\renewcommand{\FoMEbody}{\fontsize{9}{11.8}\selectfont\hyphenpenalty=10000\exhyphenpenalty=10000}
\section*{Prompt templates for multi-objective optimization}
{\small
The unconstrained prompt describes the design goals in words. In baseline FoME, each expert proposes molecules and scores candidates for its assigned property. The examples below use the activation barrier.
\FoMEslot{N} is the requested number of proposals, \FoMEslot{context} specifies the molecule pool or examples, and \FoMEslot{format_instructions} supplies the required response format.\par}
\medskip

\noindent\begin{minipage}{\linewidth}
\captionof{table}{Unconstrained multi-dimensional few-shot generation}
\label{tab:prompt-free}
\FoMEbody
\begin{tabularx}{\linewidth}{@{}>{\raggedright\arraybackslash}p{.154\linewidth}@{\hspace{.024\linewidth}}>{\raggedright\arraybackslash}X@{}}
\toprule
\FoMErole{System} &
    You are an expert chemist tasked with designing novel azo photoswitches for solar thermal energy storage. Your goal is to propose molecules that can be used to store solar energy efficiently. Please only answer with SMILES strings and focus on the diversity of the proposed molecules. \\
\addlinespace[4pt]
\FoMErole{User} &
    Tasks:\par
    1. Identify the key properties of a high-performing photoswitch for solar thermal energy storage.\par
    2. Improve the following pool of photoswitches with \FoMEslot{N} new photoswitches that excel in half-life time, energy density, solar absorption efficiency, and are feasible to synthesize.\par
    Photoswitch Pool:\par
    \FoMEslot{context}\par
    \FoMEslot{format_instructions}\par
    Only return novel azo photoswitch molecules in valid SMILES format. Each molecule must contain a nitrogen double bond (N=N) that connects  two separate ring structures. The scores should be in the range of 1 to 10. \\
\bottomrule
\end{tabularx}
\end{minipage}\par

\vspace{14pt}
\noindent\begin{minipage}{\linewidth}
\captionof{table}{Baseline FoME generation and cross-evaluation for the activation barrier}
\label{tab:prompt-fome}
\FoMEbody
\begin{tabularx}{\linewidth}{@{}>{\raggedright\arraybackslash}p{.154\linewidth}@{\hspace{.024\linewidth}}>{\raggedright\arraybackslash}X@{}}
\toprule
\multicolumn{2}{@{}l}{\FoMEgroup{Candidate generation}} \\
\addlinespace[1.5pt]
\FoMErole{System} &
    You are an expert chemist tasked with designing novel azo photoswitches for solar thermal energy storage. Your goal is to propose molecules that can be used to store solar energy efficiently and have a high activation barrier for thermal back-conversion. Please only answer with SMILES strings and focus on the diversity of the proposed molecules. \\
\addlinespace[4pt]
\FoMErole{User} &
    Tasks:\par
    1. Identify the key properties of a high-performing photoswitch for solar thermal energy storage.\par
    2. Based on the following molecules, please propose \FoMEslot{N} unique photoswitches that have a higher activation barrier such that the cis-isomer has long shelf life and can be converted back to the trans-isomer by thermal back-conversion.\par
    Examples:\par
    \FoMEslot{context}\par
    \FoMEslot{format_instructions} \\
\midrule
\multicolumn{2}{@{}l}{\FoMEgroup{Cross-evaluation}} \\
\addlinespace[1.5pt]
\FoMErole{System} &
    You are an expert chemist tasked with scoring novel azo photoswitches for solar thermal energy storage. Your goal is to score new molecules that can be used to store solar energy efficiently. The score should be in a range of 1 to 10. \\
\addlinespace[4pt]
\FoMErole{User} &
    Tasks:\par
    Based on the following examples, how well do the following photoswitches perform in terms of the activation barrier of thermal cis-trans isomerization on a scale of 1 to 10? The higher the barrier, the higher the score.\par
    Examples:\par
    \FoMEslot{context}\par
    \FoMEslot{format_instructions} \\
\bottomrule
\end{tabularx}
\end{minipage}\par

\endgroup

\begin{algorithm}[!htbp]
\small
\caption{Iterative fine-tuning for inverse design}
\label{alg:iterative-finetune}
\begin{algorithmic}[1]
\Require initial pool $\mathcal{P}_0$; objectives $\mathcal{O}$ with per-objective
         standard deviation $\sigma_{o,0} = \operatorname{std}\{y_o(m) : m \in \mathcal{P}_0\}$;
         one generative expert $G_{o,0}$ per objective $o \in \mathcal{O}$;
         offset $\beta_o$ ($0.4$ for activation barrier and energy density, $0.75$ for
         solar conversion efficiency) and spread $\gamma = 0.2$, both in units of
         $\sigma_{o,0}$; temperature range $\mathcal{T}$; prompts per step $N_\mathrm{prompt}$;
         budget $B=500/\left|\mathcal{O}\right|$; max sweeps $S=5$; steps $N_\mathrm{steps}$;
         minimum pool size $n_{\min}=30$; minimum scale $s_{\min}=0.05$
\State $\mathcal{P}_{o,0} \gets \mathcal{P}_0$ for all $o \in \mathcal{O}$
\For{$t = 1$ \textbf{to} $N_\mathrm{steps}$}
    \ForAll{$o \in \mathcal{O}$} \Comment{generation per expert}
        \State $G_{o,t} \gets \textsc{SFT}(G_{o,t-1}, \mathcal{P}_{o,t-1})$
        \State $M_{o,t-1} \gets \operatorname{median}\{y_o(m) : m \in \mathcal{P}_{o,t-1}\}$
        \State Sample $\{v_i\}_{i=1}^{N_\mathrm{prompt}} \sim
               \mathcal{N}(M_{o,t-1} + \beta_o\sigma_{o,0},\, \gamma\sigma_{o,0})$
        \State $\mathcal{S}_{o,t} \gets \emptyset$, \quad $j \gets 0$
        \While{$|\mathcal{S}_{o,t}| < B$ \textbf{and} $j < S$}
            \ForAll{$\tau \in \mathcal{T}$}
                \State $\mathcal{C} \gets G_{o,t}(\{v_i\}_{i=1}^{N_\mathrm{prompt}},\, \tau)$
                \State $\mathcal{C} \gets \textsc{Filter}(\mathcal{C})$
                       \Comment{drop invalid or unscorable molecules}
                \State $\mathcal{C} \gets \textsc{Dedup}(\mathcal{C},\,
                       \mathcal{S}_{o,t} \cup \mathcal{P}_{o,t-1})$
                \State $\mathcal{S}_{o,t} \gets \mathcal{S}_{o,t} \cup \mathcal{C}$
            \EndFor
            \State $j \gets j + 1$
        \EndWhile
    \EndFor
    \State $\mathcal{S}_t \gets \bigcup_{o \in \mathcal{O}} \mathcal{S}_{o,t}$;
           compute $y_o(m)$ for all $m \in \mathcal{S}_t$, $o \in \mathcal{O}$
           \Comment{QM pipeline}
    \ForAll{$o \in \mathcal{O}$} \Comment{adaptive selection per expert}
        \State $\mathcal{P}_{o,t} \gets \mathcal{S}_t$, \quad $s \gets 1$
               \Comment{fallback if no scale qualifies}
        \While{$s > s_{\min}$}
            \State $\mathcal{A}_o \gets \{m \in \mathcal{S}_t :
                   y_o(m) \geq M_{o,t-1} + s\,\beta_o\sigma_{o,0}\}$
            \If{$|\mathcal{A}_o| \geq n_{\min}$}
                \State $\mathcal{P}_{o,t} \gets \mathcal{A}_o$
                \State \textbf{break}
            \EndIf
            \State $s \gets s/2$
        \EndWhile
    \EndFor
\EndFor
\State \Return $\{\mathcal{P}_{o,N_\mathrm{steps}}\}_{o \in \mathcal{O}}$
\end{algorithmic}
\end{algorithm}

\clearpage

\section*{Supplementary Note 1\quad Computational details}\label{secA1}

The target properties of relevance for a MOST system are the isomerization quantum yield ($\Phi_\mathrm{iso}$), photoisomer half-life ($t_{\sfrac{1}{2}}$), energy density ($\Delta H_{\mathrm{storage}}$), solar conversion efficiency ($\eta_\mathrm{limit}$), and the absorption spectrum overlap of the isomer couple. Throughout the Supplementary Information, superscripts $E$ and $Z$ label quantities of the \trans\ and \cis\ isomer, respectively, as introduced in~\emph{Methods}.

\paragraph*{Quantum yield} 

The isomerization quantum yield is an important indicator for efficient MOST systems. It can be estimated from the fraction of trajectories that end in isomerization, assessed via the CNNC dihedral angle $\omega_\mathrm{dhl}$ at the trajectory endpoint, that is
\[\Phi_\mathrm{iso} = \frac{N_{\mathrm{iso}}}{N_{\mathrm{traj}}}\,,\]
where a trajectory ends in isomerization if $\omega_\mathrm{dhl} \in [0,\,\tfrac{\pi}{2}]$ for azobenzene derivatives.
In principle, $\Phi_\mathrm{iso}$ can be estimated from nonadiabatic molecular dynamics by propagating Wigner-sampled trajectories after excitation and counting the fraction that ends in the target isomer. The resulting yield depends on the excitation wavelength. Machine-learning potentials for excited states make this increasingly feasible~\cite{martykaOMNIP2xUniversalNeural2025, zhangMLatomSoftwareEcosystem2024}, but the procedure is still too costly for screening, so we set $\Phi_\mathrm{iso}=1$.

\paragraph*{Half-life}

To calculate the half-life of the \cis\ isomer, we fall back to the Eyring equation~\citep{eyring_activated_1935} of transition-state theory (TST), which describes the relation of the transition rate $k$ of a chemical reaction to the Gibbs energy of activation $\Delta G^\ddagger$, that is

\[
k = \kappa \frac{k_B T}{h} e^{-\Delta G^\ddagger/(RT)}\,,
\]
where $\kappa$ is the transmission coefficient, $k_B$ is the Boltzmann constant, $h$ is the Planck constant, $R$ is the molar gas constant, and $T$ is the temperature. With the simplifying assumption that $\kappa = 1$, we estimate the transition rate from the transition-state activation barrier, which yields the half-life
\[
t_{\sfrac{1}{2}} = \frac{\ln(2)}{k}\,,
\]
as the solution of a first-order reaction kinetics process $C(t)$ with an initial substance concentration $C_0$, that is
\[
C\left(t_{\sfrac{1}{2}}\right) = C_0 e^{-kt_{\sfrac{1}{2}}} \,.
\]

\paragraph*{Energy storage density} 

We define the energy storage density as the enthalpy difference between \trans\ and \cis\ isomer states per unit mass, that is

\[
\Delta H_{\mathrm{storage}} = \frac{H^Z - H^E}{M_W}\,,
\]
where $M_W$ is the molecular weight.

\paragraph*{Absorption spectra overlap}

Another criterion for efficient \trans--\cis\ isomerization in a MOST system is that the solar absorption spectra of the two isomers should not overlap. The absorption spectra are approximated by computing the vertical excitation energies and oscillator strengths for ground state and excited states. The resulting excitation energies are summed up by broadened Gaussian curves with a full width at half maximum of $\SI{0.25}{\eV}$, resulting in two continuous extinction coefficient spectra in the form of non-negative functions $\varepsilon^E(\lambda)$ and $ \varepsilon^Z(\lambda)\,$, which depend on the wavelength $\lambda$. The spectral overlap score is the integral of the area-normalized minimum, that is

\[
J(\varepsilon^E, \varepsilon^Z) = \int_\lambda \min \left(\tilde{\varepsilon}^E, \tilde{\varepsilon}^Z\right) \, d\lambda \in [0, 1] \,,
\]
where the minimum is taken over the area-normalized spectra,
\[
    \tilde{\varepsilon}^{E/Z}\left(\lambda\right) = \left( \int_{\lambda'} \varepsilon^{E/Z}\left(\lambda'\right) \, d\lambda' \right)^{-1} \varepsilon^{E/Z}\left(\lambda\right)\,.
\]
\paragraph*{Solar power conversion efficiency}

The absorption spectrum of the \trans\ isomer should overlap well with the incoming solar power to initiate the photoisomerization process. Borjesson et.~al.~\citep{borjessonEfficiencyLimitMolecular2013} and Kuisma et.~al.~\citep{kuismaOptimizationNorbornadieneCompounds2016} introduced an equation to estimate an upper limit for this agreement by integrating over the solar irradiance spectrum $E_\mathrm{AM1.5}$~\citep{g03_committee_tables_nodate} of related properties. We use the form applied in recent computational screening studies~\citep{hillers-bendtsenSearchingChemicalSpace2023,schjeldeSemiautomatedScreeningAzobezenes2025}:

\begin{equation}
\label{eq:eta-limit}
\begin{aligned}
\eta_{\mathrm{limit}} &= \Delta H^{\prime}_{\mathrm{storage}} \cdot \left(\int_{0}^{\infty} E_\mathrm{AM1.5}(\lambda)\,d\lambda\right)^{-1}\\[-1pt]
 &\quad \int_{0}^{\lambda_{\mathrm{cut}}} \frac{E_\mathrm{AM1.5}(\lambda) \cdot \lambda}{h c} A(\lambda) S(\lambda) \, d\lambda \,.
\end{aligned}
\end{equation}
Here $\Delta H^{\prime}_{\mathrm{storage}} = H^Z - H^E$ is the enthalpy difference per mole and $\Delta E_\mathrm{cut} = \Delta H^\prime_\mathrm{storage} + \Delta G^\ddagger$ is the minimum photon energy required to initiate isomerization and $\lambda_\mathrm{cut}=hc/\Delta E_\mathrm{cut}$ the corresponding wavelength threshold. $A(\lambda)$ describes the attenuation of sunlight and $S(\lambda)$ accounts for the competing absorption of the metastable and parent isomers. Both are modeled via the Beer--Lambert law at a total concentration of \SI{1}{M} with $c^E = c^Z = 0.5\,\si{M}$ for the reactant (\trans\ isomer) and product (\cis\ isomer), where $\varepsilon^E(\lambda)$ and $\varepsilon^Z(\lambda)$ are the corresponding molar extinction coefficients, i.e.,

\begin{align*}
A(\lambda) &= 1 - 10^{-(\varepsilon^E(\lambda)c^E + \varepsilon^Z(\lambda) c^Z) \cdot L}\,, \\
S(\lambda) &= \frac{\varepsilon^E(\lambda) c^E}{\varepsilon^E(\lambda) c^E + \varepsilon^Z(\lambda) c^Z}\,.
\end{align*}
For our calculations we use a standard optical path length of  $L=1 $ \si{\centi\meter}. Furthermore, with the fraction of absorbed photons modeled by $S(\lambda)$ we assume an isomerization quantum yield of $1$.

\paragraph*{Ensemble averaging}

\begin{figure}
\centering
\resizebox{\textwidth}{!}{%
\input{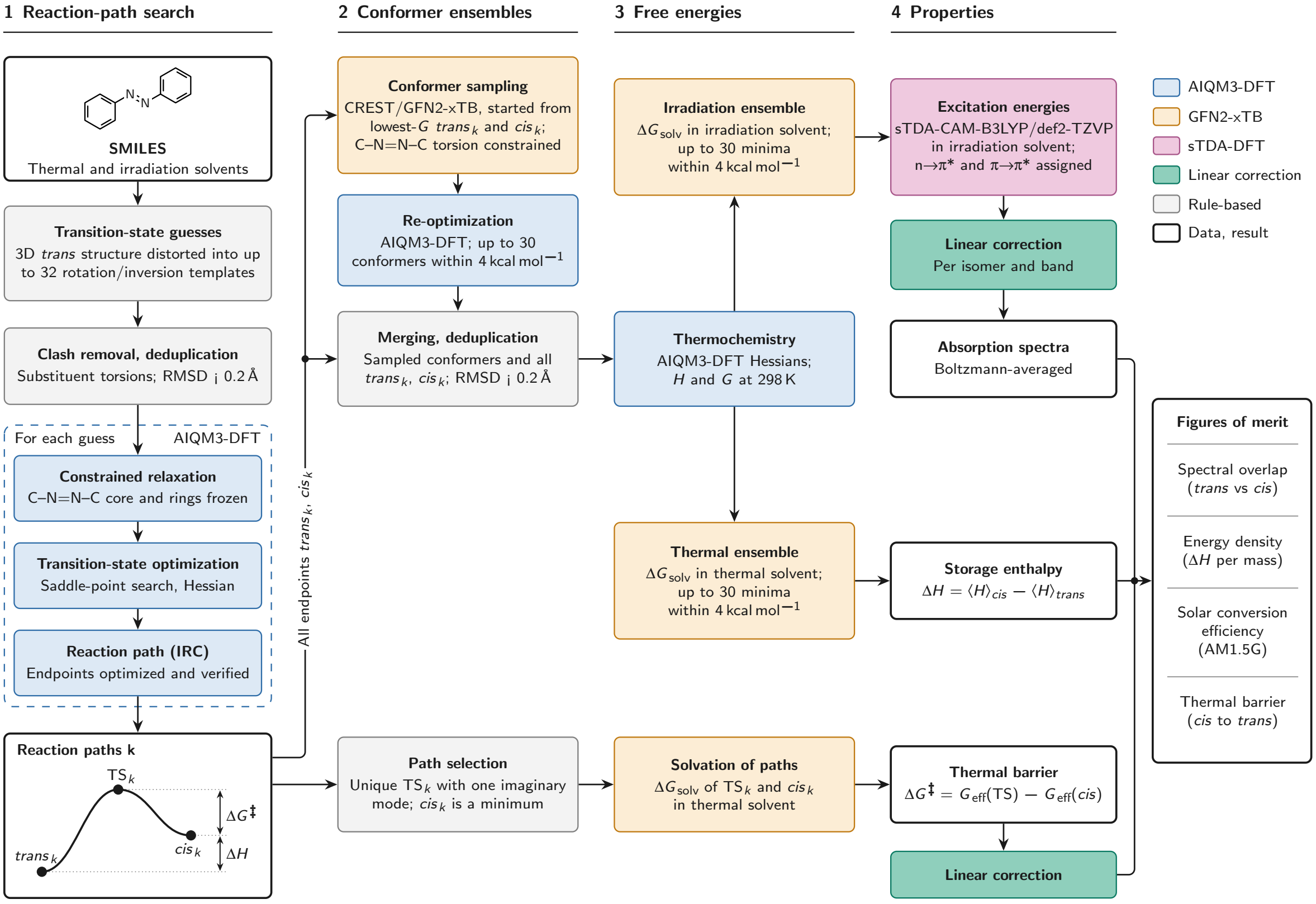}
}
\caption{Overview of the QM estimation pipeline for MOST properties. Box colours
indicate the method. AIQM3-DFT combines a GFN2-xTB baseline with a neural-network
correction towards density functional theory (DFT). (1)~Up to 32 rotation and
inversion templates of the \trans\ isomer serve as transition-state (TS) guesses.
Each unique guess is optimized and followed along the intrinsic reaction coordinate
(IRC) to its \trans\ and \cis\ endpoints, which gives the reaction paths $k$.
(2)~The endpoints of lowest free energy seed a CREST search in implicit toluene
(ALPB), and the re-optimized conformers are merged with all endpoints. (3)~Free
energies $G$ for Boltzmann-averaged properties combine harmonic AIQM3-DFT thermochemistry with $\Delta G_\mathrm{solv}$,
the difference between GFN2-xTB single-point energies (without D4 dispersion) in ALPB
solvent and in the gas phase. The \trans\ and \cis\ conformers are ranked
separately in each solvent. (4)~$\langle H\rangle$ is the Boltzmann-averaged enthalpy.
$G_\mathrm{eff}=-RT\ln\sum_i g_i \exp(-G_i/RT)$ runs over all selected reaction paths,
where $g_i$ is the degeneracy factor.
Excitation energies and $\Delta G^\ddagger$ are corrected by linear fits to
experimental data, whereas $\Delta H$ is not.}
\label{fig:estimation-overview}
\end{figure}

The energy storage and thermal rate of back-conversion of the MOST systems depend on a population of \trans\ and \cis\ conformers. $\mathcal{C}_E$ and $\mathcal{C}_Z$ denote the sets of optimized $E$- and $Z$-conformers; $\mathcal{C}_\mathrm{TS}$ collects the transition-state structures connecting each $Z$-conformer to its $E$ counterpart. $G_i^{E/Z}$ is the Gibbs free energy of conformer $i$ in the $E$ or $Z$ ensemble, $G_{\min}^{E/Z}$ the lowest value within that ensemble, and $H_j^{E/Z}$ the corresponding conformer enthalpy.  The thermal isomerization from \cis\ to \trans\ can take several pathways, specifically rotation around the dihedral CNNC angle and nitrogen inversion on one of the CNN angles. To account for these possibilities, we incorporate Boltzmann weights of conformer free energies over the population of the isomers. The thermal rate constants of the reaction pathways are summed up and their per-conformer rate constants are weighted by
\[
w_{i}^{E/Z} = \frac{g^{E/Z}_i e^{-(G_i^{E/Z} - G_{\mathrm{min}}^{E/Z})/(RT)}}{\sum_{j=1}^{n} g^{E/Z}_j e^{-(G_j^{E/Z} - G_{\mathrm{min}}^{E/Z})/(RT)}}\,,
\]
where $g^{E/Z}_i$ is the degeneracy factor, i.e. the number of optical isomers divided by the symmetry number.
The population-averaged energy storage is now given as
\[
\Delta H_{\mathrm{storage}} = \frac{1}{M_W}\left(\sum_{j\in \mathcal{C}_\mathrm{Z}} w_j^Z H_j^Z - \sum_{j\in \mathcal{C}_\mathrm{E}} w_j^E H_j^E\right)\,.
\]
Similarly the molar absorption spectra for estimating the MOST efficiency of the system are the Boltzmann-average of the per conformer spectra
\[
\varepsilon^{E/Z}(\lambda) = \sum_{i \in \mathcal{C}_\mathrm{E/Z}} w_i^{E/Z} \varepsilon_i^{E/Z}(\lambda)\,.
\]
The thermal rate constant per \cis\ conformer is the sum of parallel pathways that the \cis\ isomer can take, i.e.,
\[
k_i = \sum_{j\in \mathcal{C}_\mathrm{TS}} k^\mathrm{TS}_{i,j}\,.
\]
The total rate constant then results from the Boltzmann-average over the population of \cis\ endpoints $\tilde{\mathcal{C}}_Z$ of the valid pathways
\begin{equation}
\begin{aligned}
k_{\mathrm{total}} &= \sum_{i\in \tilde{\mathcal{C}}_{Z}} w_{i}^{Z} k_i\\
 &= \frac{k_B T}{h} \frac{\sum\limits_{i\in \tilde{\mathcal{C}}_{Z},\, j \in \mathcal{C}_\mathrm{TS}} g^\mathrm{TS}_{i,j} e^{-G^\mathrm{TS}_{i,j}/(RT)}}{\sum\limits_{\ell \in \tilde{\mathcal{C}}_Z} g^Z_{\ell} e^{-G^Z_{\ell}/(RT)}}\,.
\end{aligned}
\label{eq:ab}
\end{equation}
An overview of the property estimation pipeline is illustrated in~\Cref{fig:estimation-overview}.

\paragraph*{Synthesizability}

Synthetic accessibility (SA) of the substance is a key factor in molecular design for MOST. Since our goal is to synthesize a compound after the optimization step, we incorporate a measure for how synthesizable the molecule is. A popular and computationally cheap descriptor is the SA score~\cite{ertlEstimationSyntheticAccessibility2009} provided by the cheminformatics library RDKit. 

\subsection*{Screening pipeline accuracy}

A critical point for validating the optimization scheme is to have comparable measurements for the fitness of the generated molecules. This can be done with the above performance descriptors calculated in a standardized scheme. Experimental values are usually measured in solution, with solvents and setups that differ between publications, which makes literature values hard to compare directly.
Computing all descriptors with one standardized scheme gives a consistent way to set compounds in relation to their fitness scores, such that our approach is more feasible than finding reference data with similar experimental setups. 
This raises the question whether the relation of two compounds on their artificial fitness score holds true to the relation of their estimated properties and, even more importantly, to the actual properties, which are determined via experimental measurements.

In virtual screening pipelines an approximation error towards DFT-level is taken into account by using fast composite methods like the xTB family of methods. These reproduce the relative trends of different molecules fairly well. However for the set of quantum-chemical properties relevant in MOST, the absolute errors dictate the accuracy of fitness scores due to overlap calculations with the solar spectrum. This can be seen from the conversion efficiency~\cref{eq:eta-limit}, where the integral overlap depends on the absolute values of the solar spectrum and the photon energy cutoff. For this reason we chose the neural network method AIQM3, part of the AIQM family of neural network potentials. AIQM3 is a $\Delta$-ML method, trained to correct the baseline method GFN2-xTB with D3-BJ dispersion correction towards coupled-cluster and DFT accuracy.

\subsubsection*{Benchmarks}

We benchmark the property calculations of our screening pipeline for storage enthalpy, activation barrier and absorption spectra
against DFT and experimental values using AIQM3 at DFT-level (\aiqmdft) for geometry and transition-state optimizations using the Sella molecular saddle point optimizer~\citep{hermes_sella_2022} and the geomeTRIC package~\citep{wang_geometry_2016} as a fallback, as well as thermochemistry estimations including electronic energy, enthalpy and free energy.
In our tests we noticed unreasonable negative outliers in the storage enthalpies for photoswitches containing Cl atoms with AIQM3 at CCSD-level (\aiqmccsd). The \aiqmdft checkpoint showed similar accuracy while fitting the linear correlation towards the reference enthalpies including Cl atoms.

\paragraph*{Free energy of activation}
The activation barrier is the effective free-energy difference between all valid transition-state pathways (only one imaginary frequency below $-\SI{5}{\cm^{-1}}$) and the \cis\ endpoints (true minimum) of their intrinsic reaction coordinate (IRC) paths, each weighted by their degeneracy factors as of \Cref{eq:ab}.
The calibration of the estimates is shown in~\suppref{fig:ab-acc}.
For context, the mean absolute error for $11$ azoheteroarene barriers, which are part of our calibration set, ranges from $1.0$--$\SI{2.0}{\kcal\per\mol}$ for the best DFT functionals, and averages $2.2$--$\SI{2.3}{\kcal\per\mol}$ over all $28$ tested functionals, without correction~\citep{adrionBenchmarkingDensityFunctionals2021}.
Before calibration, \aiqmccsd and \aiqmdft systematically underestimate the barriers of our calibration set, with a mean absolute error of $\SI{4.38}{\kcal\per\mol}$ for \aiqmccsd and $\SI{6.59}{\kcal\per\mol}$ for \aiqmdft. The maximum errors are $\SI{5.0}{\kcal\per\mol}$ (\aiqmccsd) and $\SI{3.9}{\kcal\per\mol}$ (\aiqmdft) after calibration.
The calibration set of $37$ experimentally measured azoarenes from literature is not balanced in azo-subtypes.
Only two are aminoazobenzenes and only six are donor-substituted while $29$ are classified as standard azoarenes.
As illustrated in~\suppref{fig:class_calibration}, the linear calibration on this set introduces a class-dependent offset for the two aminoazobenzenes by around $\SI{+2}{\kcal\per\mol}$ and donor-substituted by $\SI{+1.3}{\kcal\per\mol}$, while azobenzenes are underestimated by $\SI{-0.4}{\kcal\per\mol}$, indicating a likely cause for oracle reward exploitation.

\begin{figure}[!htbp]
\centering    \includegraphics[width=\textwidth,height=.62\textheight,keepaspectratio]{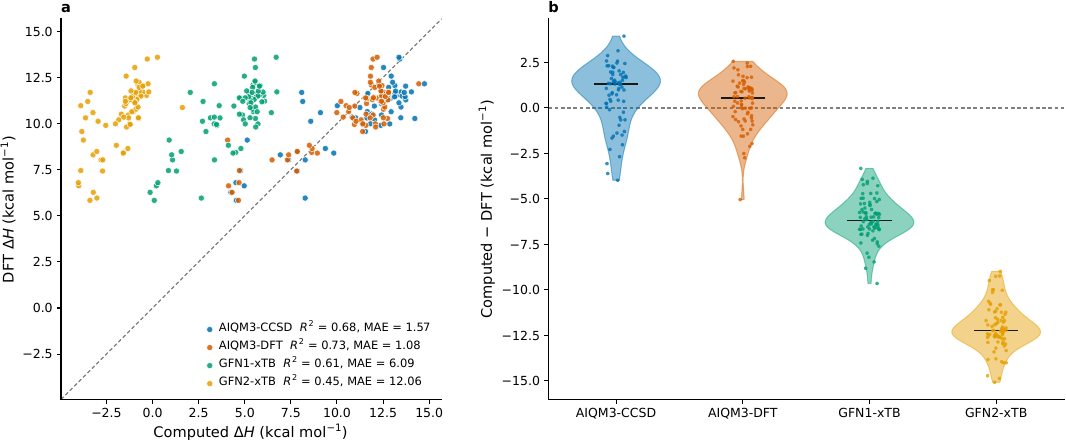}
    \caption{Storage enthalpies of $78$ azobenzene derivatives computed at different levels of theory and compared to DFT ($\omega$B97X-D3). The storage enthalpies are based on the Boltzmann-average of \trans\ and \cis\ isomers sampled with CREST (GFN2-xTB) and optimized with the highlighted method. The Boltzmann weights contain SMD solvation corrections~\citep{marenich_universal_2009} in all cases. (a) Linear correlation plot of GFN1-xTB, GFN2-xTB, \aiqmccsd, and \aiqmdft towards true DFT accuracy. We have removed $9$ outliers for \aiqmccsd, all Cl-containing compounds with unphysical negative storage enthalpies. For \aiqmdft, two compounds have no storage enthalpy result. (b) Box plots of the error distributions of composite methods.}
\label{fig:es-acc}
\end{figure}

\paragraph*{Storage enthalpy} Similarly, the storage enthalpies are based on the enthalpy difference of Boltzmann-weighted \trans\ and \cis\ ensembles sampled via CREST (GFN2-xTB~\citep{bannwarth_gfn2-xtbaccurate_2019}) and have been compared on the deduplicated set of conformers. In this particular subset, the DFT ($\omega$B97X-D3) energies are highly comparable to the DLPNO-CCSD~\citep{riplinger_efficient_2013} correction. This is why we chose to do further analysis on a larger set of DFT-evaluated $78$ azobenzene derivatives. The accuracy of the method-wise energy storage approximations is illustrated in~\Cref{fig:es-acc} and show that Boltzmann-averaged \aiqmdft agrees well with the reference calculations while preserving absolute energy differences (MAE $\sim\SI{1.08}{\kcal\per\mol}$).
The semi-empirical methods recreate a similar trend line but suffer from systematic errors that must  be linearly corrected for absolute agreement.

\begin{figure}[!htbp]
    \centering
    \includegraphics[width=\linewidth,height=.62\textheight,keepaspectratio]{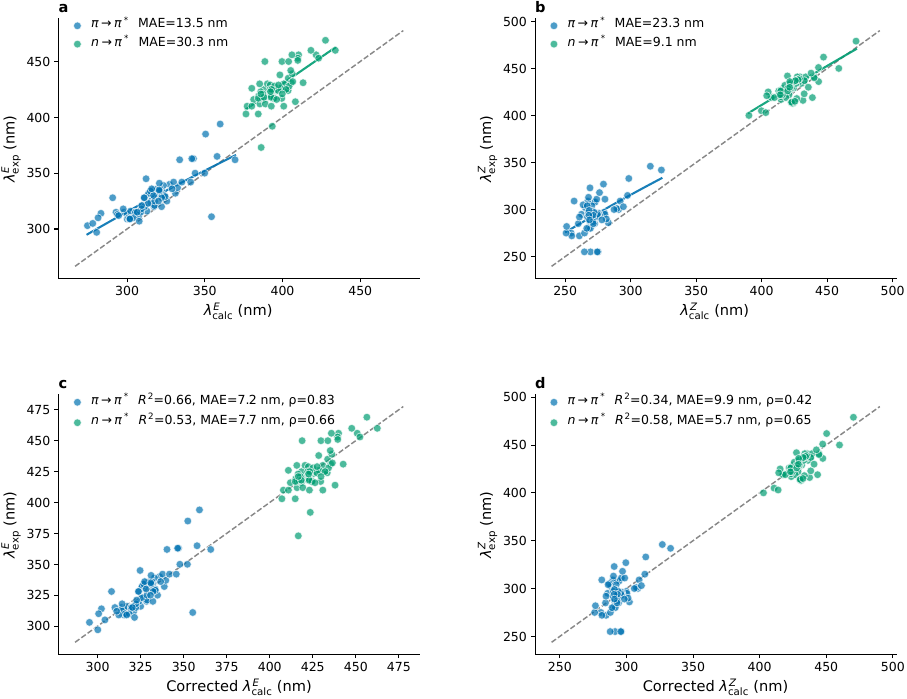}
    \caption{Calibration of the calculated absorption wavelengths for \aiqmdft geometries against experimental absorption maxima for the $\pi\to\pi^\ast$ and $n\to\pi^\ast$ bands. (a) $E$ and (b) $Z$ isomer with the Huber regression fit per band; (c) and (d) the corresponding calibrated values. The experimental reference maxima span $297$--$\SI{394}{\nano\meter}$ $(\pi\to\pi^\ast)$ and $373$--$\SI{489}{\nano\meter}$ $(n\to\pi^\ast)$ for the E isomers, and $255$--$\SI{346}{\nano\meter}$ $(\pi\to\pi^\ast)$ and $400$--$\SI{479}{\nano\meter}$ $(n\to\pi^\ast)$ for the Z isomers.}
    \label{fig:spectra-calib-aiqm3dft}
\end{figure}

\begin{figure}[!htbp]
    \centering
    \includegraphics[width=\linewidth,height=.62\textheight,keepaspectratio]{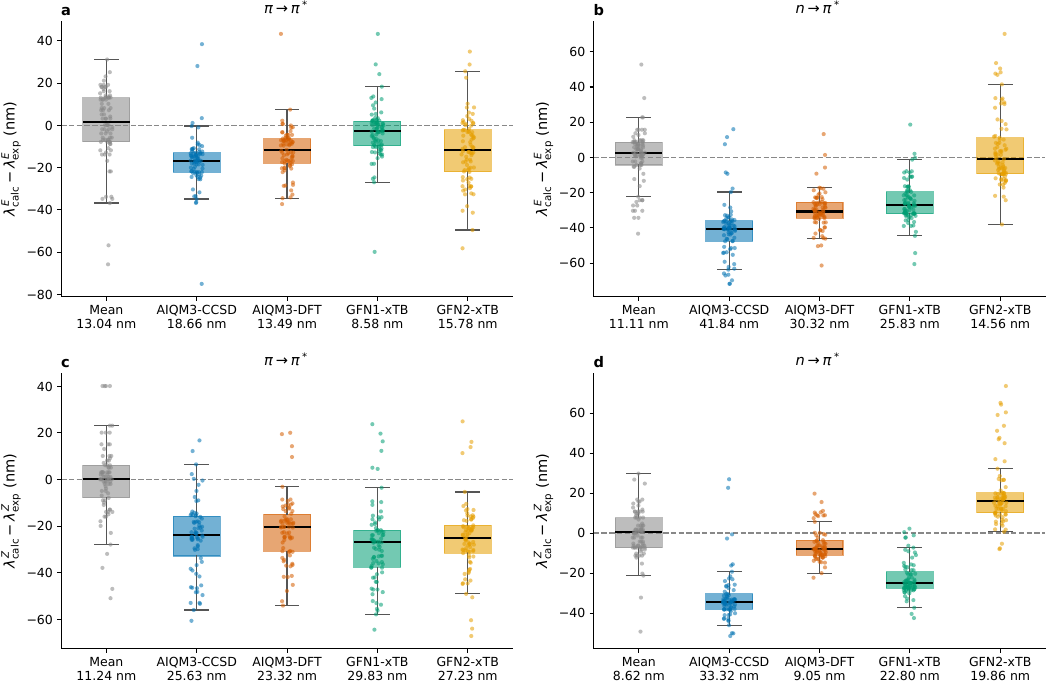}
    \caption{Residual distributions of calculated absorption wavelengths against experimental reference wavelengths per isomer, band and ground-state method, before calibration. The \textit{mean} baseline predicts the mean experimental wavelength of each band. Numbers below the method names denote the mean absolute error.}
    \label{fig:spectra-residual-boxes}
\end{figure}

\paragraph*{Absorption spectra} The absorption characteristics of \trans\ and \cis\ isomers are benchmarked by computing the vertical excitation energies and oscillator strengths of the lowest singlet transitions for both isomers and comparing the resulting band positions---in particular the absorption maximum $\lambda_\mathrm{max}$ of the $n\!\rightarrow\!\pi^\ast$ and $\pi\!\rightarrow\!\pi^\ast$ bands---against reference TD-DFT calculations and, where available, experimental UV--vis spectra. As for the storage enthalpies, the spectra are evaluated on the Boltzmann-averaged conformer ensembles, and the broadened extinction-coefficient curves $\varepsilon^{E/Z}(\lambda)$ enter the spectral-overlap (J) and energy-storage-efficiency descriptors defined above.
We extended the work of Schjelde et~al.~\citep{schjeldeSemiautomatedScreeningAzobezenes2025}, where absorption spectra have been determined by broadening the strongest oscillator of $f_{\mathrm{osc}} > 0.01$ of the \textsc{xtb4stda} lowest energy conformer's excited states. Specifically, the Boltzmann-average is taken over the excited-state peaks for $\pi\to\pi^\ast$ and $n\to\pi^\ast$ absorption wavelengths, separately, per conformer and isomer type. Since the summation of Gaussian functions can coalesce into new spectral peaks, the averaged $\pi\to\pi^\ast$ and $n\to\pi^\ast$ are extracted separately per band type. The calculated wavelengths are benchmarked against experimental measurements of $79$ distinct photoswitches extracted from The Photoswitch Dataset~\citep{griffithsDatadrivenDiscoveryMolecular2022} and calibrated via Huber regression to correct systematic errors of the DFT-based sTDA method (ORCA, simplified Tamm–Dancoff approximation~\citep{grimme_simplified_2013} on a CAM-B3LYP/def2-TZVP reference wavefunction~\citep{yanai_new_2004,weigend_balanced_2005} with CPCM-SMD implicit solvation~\citep{garcia-rates_effect_2020,marenich_universal_2009}). The calibrated comparison of \aiqmdft based absorption wavelengths is depicted in \Cref{fig:spectra-calib-aiqm3dft}, indicating agreement with experiment after calibration (calibrated MAE $5.7$--$\SI{9.9}{\nano\meter}$ across bands). Huber regression was chosen to decrease the influence of systematic outliers potentially caused by the excited-state method of choice, conformer quality, experimental disagreement, or measurement errors. The approach has been tested with different QM methods, specifically \aiqmccsd, \aiqmdft, GFN1-xTB, and GFN2-xTB. The residual errors towards the experimental values before and after calibration are represented in \Cref{fig:spectra-residual-boxes}. The residual errors indicate a systematic shift of $\pi\to\pi^\ast$ and $n\to\pi^\ast$ wavelengths regardless of the underlying ground-state method in use, whereby \aiqmdft performs most robustly among the four methods, keeping in mind the enthalpy collapse of \aiqmccsd for chlorine atoms.

Throughout this work, \aiqmdft denotes the UAIQM checkpoint~\citep{chen_2025_15382437} \texttt{uaiqm\_gfn2xtbstar@dft} (version $20240619$), which we use for all screening results. Although the CCSD-level checkpoint (\texttt{uaiqm\_gfn2xtbstar@cc}, version $20250115$, labeled \aiqmccsd) gives a lower barrier MAE, it yields unphysical storage enthalpies for Cl-containing molecules, which the generative models propose. We therefore use \aiqmdft for all properties.

\FloatBarrier

\backmatter

\bibliography{FoME-references}